\documentclass[letterpaper]{article}
\usepackage[preprint]{aaai2027}
\usepackage[hyphens]{url}
\usepackage{graphicx}
\graphicspath{{figures/}}
\usepackage{natbib}
\usepackage{caption}
\usepackage{algorithm}
\usepackage{algorithmic}
\usepackage{amsmath}
\usepackage{amssymb}
\usepackage{booktabs}
\usepackage{amsthm,bm}

\newtheorem{theorem}{Theorem}
\newtheorem{proposition}[theorem]{Proposition}
\newtheorem{corollary}[theorem]{Corollary}
\newtheorem{lemma}[theorem]{Lemma}
\theoremstyle{remark}
\newtheorem{remark}[theorem]{Remark}

\newcommand{\op}{\mathrm{op}}
\newcommand{\F}{\mathrm{F}}
\newcommand{\St}{\mathrm{St}}
\newcommand{\Gr}{\mathrm{Gr}}
\newcommand{\E}{\mathbb E}
\newcommand{\R}{\mathbb R}

\title{Rethinking Parameter Portability in Heterogeneous Model Transfer\thanks{Accepted at AAAI-27. This author version includes the technical appendix. Conference paper \copyright~2027 AAAI.}}
\author{
    Zi{}jing Niu\textsuperscript{\rm 1},
    Fanghui Sun\textsuperscript{\rm 1},
    Yongzheng Lu\textsuperscript{\rm 1},
    Yan Zou\textsuperscript{\rm 1},\\
    Junjun Wu\textsuperscript{\rm 1},
    Guoqi Li\textsuperscript{\rm 2},
    Jianguo Wu\textsuperscript{\rm 3},
    Ying Ma\textsuperscript{\rm 1}\corresponding
}
\affiliations{
    \textsuperscript{\rm 1}Harbin Institute of Technology\\
    \textsuperscript{\rm 2}Institute of Automation, Chinese Academy of Sciences\\
    \textsuperscript{\rm 3}Peking University\\
    \{niuzi{}jing, 24B903068, 23b903066, 24b903069\}@stu.hit.edu.cn,\\
    \{sunfanghui, y.ma\}@hit.edu.cn, guoqi.li@ia.ac.cn, j.wu@pku.edu.cn
}

\begin{document}
\maketitle

\begin{abstract}
Heterogeneous transfer can improve a recipient even when source parameters
are not themselves portable: activations, teacher behavior, target replay,
or recipient-side optimization may reconstruct the task. We formalize this
ambiguity as \emph{carrier-conditional heterogeneous transferability}.
For source parameters $S$, route information $Z_r$, and required recipient
behavior $B_t$, our theory distinguishes recovery from $S$, $Z_r$, and
their combination. A linear specialization quantifies the source's value
beyond route information. For activation-based routes, fixed-count
correspondence analysis gives subspace and local-function recovery
guarantees. In a hidden-cycle Gaussian model, we derive a matching
weak-signal threshold. Matched correct-versus-wrong-source interventions
connect these distinctions to six systems. In the primary audit, the matched
correct source exceeds a trained near-task wrong source by only $0.19$
macro F1. By contrast, increasing target replay from 0 to 300 examples
raises the source-free constructor's F1 by $70.89$ points on NYT. Static
parameter-only probes remain weak, while paired activations and teacher
behavior restore task-specific source dependence in richer routes.
Portability therefore depends on carrier and route.
\end{abstract}

\section{Introduction}

In homogeneous models, source and recipient models share a compatible
parameter space. Task adapters or parameter updates can therefore be reused
through model merging or task arithmetic, often without retraining or
access to the original data~\cite{ilharco2023editing}. This raises a harder
question: Can learned updates be reused across models with different
architectures and parameter spaces? Recent methods use parameter projection,
representation alignment, re-basing, or recipient-side construction and
report downstream gains~\cite{chen2026can,xia2025cross,cui2026transport}.
However, these gains show only that the complete transfer route is useful.
They do not show that the task capability in the source parameters was
transferred. The improvement may instead come from other information or
recipient-side training.

\begin{figure*}[!t]
    \centering
    \includegraphics[width=\textwidth]{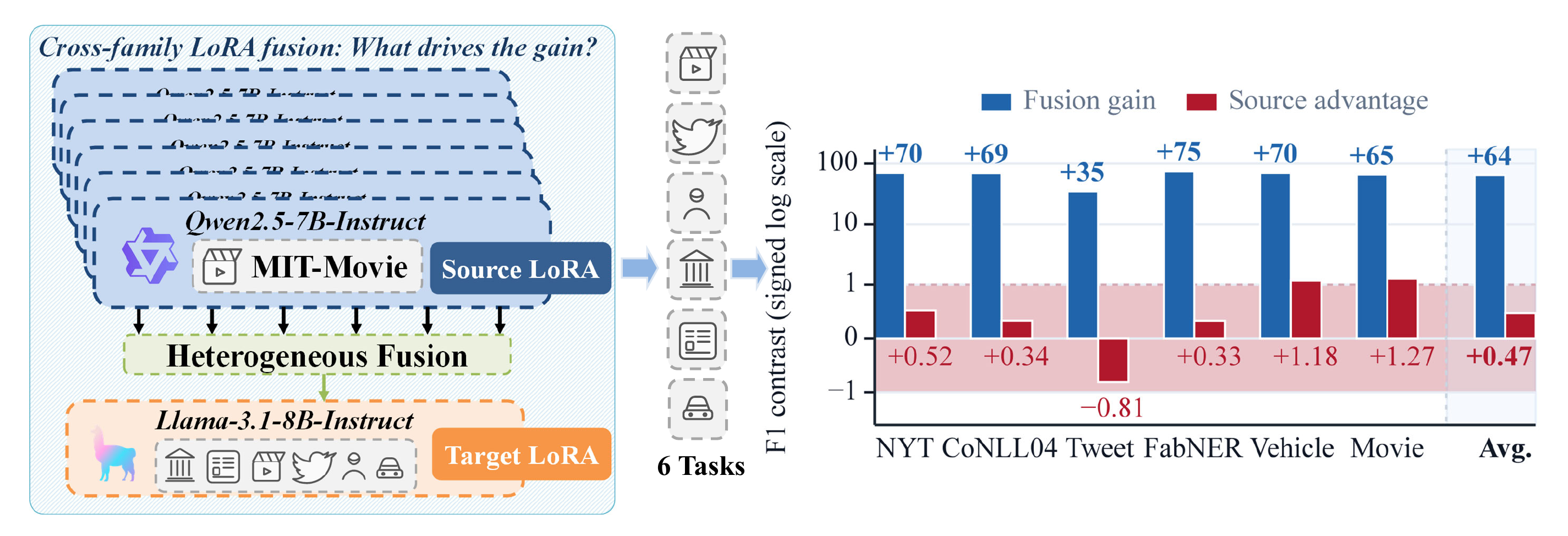}
    \caption{Motivating the attribution gap.
    Left: a source-family adapter is used to construct an adapter for a
    heterogeneous recipient. Right: blue bars show ten-source fusion gains
    over the unadapted recipient. Red bars show Correct--Wrong F1 differences
    for each task using five paired NYT-trained runs from a separate
    experiment.}
    \label{fig:motivation}
\end{figure*}

APPEAL shows a similar attribution problem in homogeneous LoRA reuse:
performance can be insensitive to both adapter task identity and trained
parameter values~\cite{liu2026appeal}. Heterogeneous routes may also use
paired activations, teacher outputs, target replay, labels, or recipient-side
training. We call each type of task-related information available to a route
a carrier. Figure~\ref{fig:motivation} motivates our central question.
Do heterogeneous transfer gains come from the source parameters or from other
carriers in the route?

To formalize this problem, we develop a carrier-conditional theory of
heterogeneous transfer. Let $S$ denote the source parameters, $Z_r$ the
other information used by route $r$, and $B_t$ the required recipient
behavior. We compare recovery of $B_t$ from $S$, $Z_r$, or both. This
separates parameter-only portability, assisted recovery, source-essential
recovery, and source bypass. A linear specialization measures the value
of $S$ beyond $Z_r$. For methods that build cross-model correspondences
from paired activations, we analyze how pairing accuracy affects
target-relevant subspace and local-function recovery. We derive
finite-sample guarantees and a matching weak-signal lower bound.

We audit six heterogeneous transfer routes using direct source replacement
when available and route-specific matched controls otherwise. In the
primary four-task HeteroFusion audit, the correct source adapter exceeds
a trained, structurally matched wrong-task adapter by only $0.19$ macro
F1. By contrast, increasing target replay from 0 to 300 raises the
source-free constructor's NYT F1 by $70.89$ points. Post-training
decompositions and static parameter probes also show weak source effects.
Yet in some settings, replacing correct-source activations or teacher
outputs with wrong-task ones causes clear performance drops. Dynamic-F
also varies systematically with activation-pairing accuracy. These
results show that portability is conditional on both carrier and route.

Our contributions are:
\begin{itemize}
    \item \textbf{Formalization.} We define heterogeneous transfer as a
    carrier-conditional recovery problem. This formulation determines
    whether the target behavior is determined by the source parameters,
    the route information, or their combination.
    \item \textbf{Theory.} We measure the additional value of the source
    parameters beyond the route information. We provide recovery
    guarantees that vary with activation-pairing accuracy, together
    with a matching weak-signal lower bound.
    \item \textbf{Audit.} We audit six transfer routes using source
    replacement or corresponding matched controls. The results show
    that large route gains do not necessarily come from the correct
    source. However, in some routes that use paired activations or
    teacher outputs, the correct source clearly outperforms sources
    trained on other tasks.
\end{itemize}

\section{Carrier-Conditional Transferability}
\label{sec:parameter-sufficiency}

\paragraph{Setup.}
Each transfer setting $\tau\in\mathcal T$ specifies context $C$ (the
recipient, architecture, and protocol), source carrier $S$, route
information $Z_r$, and required target behavior $B_t$. For a Qwen NER LoRA
transferred to Llama, these are respectively the fixed Llama setting, the
trained Qwen LoRA, any paired activations, teacher outputs, or target
replay, and the desired Llama NER behavior. We ask whether $S$, $Z_r$, or
their combination determines $B_t$.

The observations are $O_S=(C,S)$, $O_Z=(C,Z_r)$, and $O_{S,Z}=(C,S,Z_r)$.
P0 permits only static objects; P1 adds calibration inputs or paired
activations; P2 adds source behavior; and P3 adds target examples or
labels. These levels order information access, not recipient-side
computation.

Let $B_t:\mathcal T\to(\mathcal Y_t,d_t)$. For any observation $X$, its fiber
\[
 \mathcal F_X(x)=\{\tau\in\mathcal T:X(\tau)=x\},
\]
contains settings indistinguishable from $X=x$. Define the optimal
worst-case recovery error by
\begin{equation}
 R_X^\star:=\sup_{x\in X(\mathcal T)}\inf_{y\in\mathcal Y_t}
 \sup_{\tau\in\mathcal F_X(x)}d_t(y,B_t(\tau)).
 \label{eq:carrier-risk}
\end{equation}
Write $R_S^\star$, $R_Z^\star$, and $R_{S,Z}^\star$ for the three
observations. For each $x$, the decoder minimizes its worst-case error
within the fiber, and the outer supremum selects the hardest fiber.
These are ideal recovery risks, not empirical scores.

\textbf{Lemma 1 (Exact recovery from an observation).}
$R_X^\star=0$ exactly when $B_t$ is constant on every nonempty $X$-fiber,
or equivalently, when there exists a decoder $G_X$ such that
$B_t=G_X\circ X$. Moreover,
\begin{equation}
 R_X^\star\ge\frac12\sup_x\operatorname{diam}B_t(\mathcal F_X(x)).
 \label{eq:fiber-bound}
\end{equation}
Thus, indistinguishable settings requiring different behaviors preclude
exact recovery from $X$.

\textbf{Theorem 1 (Carrier-conditional heterogeneous transfer).}
For the three observations defined above,
\begin{equation}
 R_{S,Z}^\star\le\min\{R_S^\star,R_Z^\star\}.
 \label{eq:carrier-monotonicity}
\end{equation}
The risk relations distinguish five claims:
\begin{enumerate}
 \item \emph{Parameter-only portability:} $R_S^\star=0$; $(C,S)$ determines $B_t$.
 \item \emph{Assisted recovery without parameter portability:}
 $R_{S,Z}^\star=0<R_S^\star$; $Z_r$ enables recovery unavailable from $S$.
 \item \emph{Source-essential assisted recovery:} $R_{S,Z}^\star=0<R_Z^\star$;
 exact joint recovery must use $S$.
 \item \emph{Route-information sufficiency (source bypass):} $R_Z^\star=0$;
 an exact decoder can ignore $S$.
 \item \emph{Unresolved route:} $R_{S,Z}^\star>0$; even the joint
 observation is insufficient.
\end{enumerate}
Items 2 and 3 hold simultaneously when neither carrier suffices alone but
they are jointly sufficient. Define their conditional recovery values
\begin{equation}
 V_{S\mid Z}^\star=R_Z^\star-R_{S,Z}^\star,\qquad
 V_{Z\mid S}^\star=R_S^\star-R_{S,Z}^\star.
 \label{eq:conditional-values}
\end{equation}
They are nonnegative by Equation~\eqref{eq:carrier-monotonicity}; for example,
$V_{S\mid Z}^\star$ measures the reduction from adding $S$ after observing
$Z_r$. A zero worst-case value need not imply pointwise uselessness.

\emph{Proof.} Joint fibers refine marginal fibers, proving the inequality;
Lemma~1 gives the five interpretations.

Thus, a high full-route score addresses joint recoverability but
establishes neither parameter portability nor source necessity.

\paragraph{Linear specialization.}
For $h$ in a finite-dimensional task space, let $A_sh$, $Zh$, and $A_th$
be the source signal, route signal, and target effect, and set
$C_{S,Z}h=(A_sh,Zh)$. The optimal linear recovery errors are
\begin{align}
 \epsilon_S^\star
 &=\inf_T\|A_t-TA_s\|_{\rm op}=\|A_tP_{\ker A_s}\|_{\rm op},\nonumber\\
 \epsilon_Z^\star
 &=\inf_T\|A_t-TZ\|_{\rm op}=\|A_tP_{\ker Z}\|_{\rm op},\nonumber\\
 \epsilon_{S,Z}^\star
 &=\inf_T\|A_t-TC_{S,Z}\|_{\rm op}=\|A_tP_{\ker A_s\cap\ker Z}\|_{\rm op}.
 \label{eq:linear-carrier-residuals}
\end{align}
Here, $P_{\ker X}$ projects onto directions invisible to $X$; the decoder
$A_tX^\dagger$ attains the bound. Hence
$V_{S\mid Z}^{\rm lin}:=\epsilon_Z^\star-\epsilon_{S,Z}^\star\ge0$
is positive only when $S$ reveals a target-relevant direction hidden from
$Z$. For $k$ donors, stacking their observations yields
$\epsilon_{S_{1:k}}^\star=\|A_tP_{\cap_i\ker A_{s_i}}\|_{\rm op}$.
Thus, a new donor helps only by exposing a previously invisible
target-relevant direction; the same statement applies locally to Jacobian
observations in a common function space~\cite{jacot2018ntk}.

\paragraph{Activation Correspondence (P1).}
Dynamic-F uses $n$ source--target activation pairs, of which exactly $m$
remain matched under permutation $P$. With
$H_n=I_n-\mathbf{1}\mathbf{1}^{\top}/n$ and $\kappa=m/n$, centering gives
the attenuation factor
\begin{equation}
 \alpha_{m,n}=\frac{m-1}{n-1}=\frac mn-\frac{1-m/n}{n-1}.
 \label{eq:fixed-alpha}
\end{equation}
which converges to $\kappa$.

Let $X=PUA_s^\top+E_s$ and $Y=UA_t^\top+E_t$, where $U$ contains shared
latent features and $E_s,E_t$ are noise. Assume their coordinates are
independent, centered, variance-one, and $K$-sub-Gaussian, with $P$ fixed
independently. Set $M=A_sA_t^\top$, $D=d_s+d_t+\log(2/\delta)$,
$q_n=\sqrt{D/(n-1)}+D/(n-1)$, and
$\widehat C_P=(n-1)^{-1}X^\top H_nY$.

\textbf{Theorem 2 (Fixed-count correspondence recovery).}
For every fixed $P$ with $\operatorname{tr}P=m$,
\begin{align}
 \mathbb E\widehat C_P&=\alpha_{m,n}M,
 \label{eq:correspondence-expectation}\\
 \|\widehat C_P-\alpha_{m,n}M\|_{\rm op}
 &\le cK^2L_sL_tq_n=:\varepsilon_n,
 \label{eq:correspondence-concentration}
\end{align}
with probability at least $1-\delta$, where $L_s,L_t$ summarize loading
and noise scales. Let $\mathcal U_s,\mathcal U_t$ be the leading rank-$r$
left and right subspaces of $M$, and $\widehat{\mathcal U}_s,
\widehat{\mathcal U}_t$ their estimates from $\widehat C_P$.
If $M$ has gap $\gamma_r>0$, $\alpha_{m,n}\ne0$, and
$\varepsilon_n\le|\alpha_{m,n}|\gamma_r/2$, then
\begin{equation}
 \max_{j\in\{s,t\}}\|\sin\Theta(\widehat{\mathcal U}_j,\mathcal U_j)\|_{\rm op}
 \le\frac{2\varepsilon_n}{|\alpha_{m,n}|\gamma_r}.
 \label{eq:correspondence-scaling}
\end{equation}
Thus, recovery requires the attenuated gap $|\alpha_{m,n}|\gamma_r$
to dominate estimation error. The result follows from
$\operatorname{tr}(P^\top H_n)=m-1$, Hanson--Wright concentration, and
Wedin's theorem~\cite{rudelson2013hanson,wedin1972perturbation}.

To test whether this rate is estimator-specific, consider the centered
Gaussian version of the model and let $\mathcal C_{n,m}$ contain hidden
permutations fixing $m$ rows and cycling all remaining rows.

\textbf{Theorem 3 (Hidden-cycle minimax phase transition).}
Let $N=n-1$ and $M=\gamma uv^\top$ with unit $u,v$ and
$0<\gamma\le1/2$. Define
\[
 \ell_\vee=\max\{\sin^2\angle(\widehat u,u),\sin^2\angle(\widehat v,v)\},
\]
and let $\mathfrak R_\vee$ be its minimax risk over all estimators and
$u,v,P\in\mathcal C_{n,m}$. For universal constants,
\begin{equation}
 N\alpha_{m,n}^2\gamma^2+n\gamma^4\lesssim d_s+d_t
 \quad\Longrightarrow\quad\mathfrak R_\vee\gtrsim1.
 \label{eq:hidden-cycle-lower-main}
\end{equation}
Below this threshold, no estimator reliably recovers both directions.
The two terms are respectively the surviving first-order signal and
higher-order information for rematching the hidden permutation.
Conversely, Theorem~2 attains constant accuracy when
$|\alpha_{m,n}|\gamma\gtrsim q_n$. If $d_s+d_t\lesssim N$ and $n\gamma^4$
is at most a sufficiently small multiple of $d_s+d_t$, the bounds match at
\begin{equation}
 N\alpha_{m,n}^2\gamma^2\asymp d_s+d_t.
 \label{eq:hidden-cycle-threshold-main}
\end{equation}
In this regime, Equation~\eqref{eq:hidden-cycle-threshold-main} requires
$|\alpha_{m,n}|\gtrsim\sqrt{(d_s+d_t)/(N\gamma^2)}$: more samples or
stronger shared signal tolerate less correspondence, whereas larger
endpoint dimensions require more.
The lower bound uses a $\chi^2$ likelihood second moment over hidden
cycles, overlap concentration, and Fano's method~\citep{elimelech2023phase,cai2018rateoptimal,degroot1980broken}.
Appendix~\ref{app:arxiv-hidden-cycle} gives the proof.

\paragraph{Identifiability and functional recovery.}
A factorization $M=U_sKU_t^\top$ is not unique: for orthogonal $Q_s,Q_t$,
\[
 (U_s,K,U_t)\mapsto(U_sQ_s,Q_s^\top KQ_t,U_tQ_t)
\]
leaves $M$ unchanged. Hence $M$ and its source and target subspaces, not
their particular bases, are identifiable~\cite{absil2015lowrank}.
Under a known isometric embedding of $\mathcal U_t$ into local target
functions,
\begin{equation}
 \sup_{b\in\mathcal U_t,\ \|b\|\le B}\ \inf_{\widehat b\in\widehat{\mathcal U}_t}
 \|b-\widehat b\|=B\|\sin\Theta(\widehat{\mathcal U}_t,\mathcal U_t)\|_{\rm op}.
 \label{eq:local-functional-recovery}
\end{equation}
Thus, Theorem~2 controls local function-approximation error. Restricting
Theorem~3 to alternatives that vary only the target direction converts
its subspace lower bound into a constant local functional error below the
corresponding target-dimension threshold. This conclusion is local and
does not predict F1 or a full training trajectory: the theory recovers a
target-relevant subspace, not a unique cross-model parameter map.
With a Lipschitz readout and loss, an ideal gain above the baseline
guarantees positive gain if it exceeds a valid loss-error budget for
subspace, representation, mapping, implementation, and readout errors.
An F1 bound also requires control of decoding and parsing changes.

Theorem~2 predicts that the first-order recoverable signal scales with
correspondence through $|\alpha_{m,n}|$, while Theorem~3 shows that this
scaling is minimax-sharp in the stated weak-signal regime. The reported
score contrasts describe the tested interventions.
$V_{S\mid Z}^\star$ concerns optimal recovery over the task family.

\section{Matched Attribution Protocol}
\label{sec:matched-interventions}

Our protocol asks whether the complete route improves the recipient and
whether, with the route fixed, its output depends on a task-matched source.

Let $Y_r^{\rm C}$ and $Y_r^{\rm W}$ be the behaviors produced by route $r$
with the correct and trained wrong-task sources. The wrong source is
independently trained rather than random and is matched to the correct
source in model family, architecture, adapted modules, LoRA rank or
task-vector structure, and own-task validity. The intervention changes task
identity while holding source structure and validity criteria fixed.
Let $Y_t^{\rm B}$ be the recipient baseline and $g$ a higher-is-better metric.
We report the route gain and source-content effect:
\begin{equation}
 \Delta_{\rm route}^{r}=g(Y_r^{\rm C})-g(Y_t^{\rm B}),\quad
 \Delta_{\rm src}^{r}=g(Y_r^{\rm C})-g(Y_r^{\rm W}).
 \label{eq:gain-dependence}
\end{equation}
A positive $\Delta_{\rm route}^{r}$ indicates complete-route improvement;
$\Delta_{\rm src}^{r}>0$ indicates an advantage from matched source content.
Both are required for attribution, while parameter portability additionally
requires source dependence under a static P0 route.

\begin{algorithm}[t]
\captionsetup{labelsep=colon}
\caption{Direct matched-source attribution audit}
\label{alg:attribution-audit}
\begin{algorithmic}[1]
\REQUIRE Route $r$; baseline $B$; matched sources
$S_{\rm C},S_{\rm W}$; paired runs $\mathcal R$
\FOR{$q\in\mathcal R$}
    \STATE Fix the recipient, data, optimizer, schedule, and evaluator
    \STATE Evaluate $B$ and run route $r$ with $S_{\rm C}$ and $S_{\rm W}$
    \IF{route $r$ performs target-side optimization}
        \STATE Run a source-free or default-initialization control
    \ENDIF
\ENDFOR
\STATE Compute $\Delta_{\rm route}^{r}$,
$\Delta_{\rm src}^{r}$, and paired uncertainty
\ENSURE Report the route, information carrier, and both contrasts
\end{algorithmic}
\end{algorithm}

\begin{table*}[!t]
\centering
{\small
\setlength{\tabcolsep}{3.4pt}
\renewcommand{\arraystretch}{1.08}
\begin{tabular}{@{}lclll@{}}
\toprule
System
& Route
& Information carrier
& Recipient-side operation
& Main intervention \\
\midrule

HeteroFusion
& P3
& Source adapter + target replay
& Constructor training
& C / Near / Far / None \\

LoRASuite
& P1$\rightarrow$P3
& Paired activations + target data
& Mapping + optional LFT
& B / P / S / F \\

TransFusion
& P0
& Rebased task vector
& None
& B / C / W \\

Static probes
& P0
& Weights + architecture
& None
& Transport / matched null \\

Dynamic-F
& P1
& Paired activations
& Target-LoRA training
& C / W / shuffle / $\kappa$ \\

Trans-LoRA
& P2
& Teacher behavior
& Recipient optimization
& C / W / None \\

\bottomrule
\end{tabular}\par}
\caption{Audited information routes and matched interventions.}
\label{tab:audit-routes}
\end{table*}

When direct replacement is unavailable, we report route-specific
decompositions or matched controls separately, not as estimates of
$\Delta_{\rm src}^r$. Algorithm~\ref{alg:attribution-audit} summarizes
the direct audit.

Table~\ref{tab:audit-routes} covers six routes. C, W, B, and None denote
correct, wrong, baseline, and no-source arms. For LoRASuite, P is
transformed initialization, S is default initialization plus target
LFT, and F combines P with the same LFT. Only direct C/W rows estimate
$\Delta_{\rm src}^r$; LoRASuite instead uses $F-S$, and static probes
use functional and geometric nulls.

Before interpretation, we verify distinct, correctly loaded sources and
the intended parameter, activation, or logit change. Parse rate,
prediction diversity, class coverage, and own-task evaluation exclude
collapsed endpoints.

HeteroFusion and Dynamic-F use matched-run intervals for seed-level
comparisons. LoRASuite and TransFusion use paired test-item bootstraps
with the evaluated models fixed. The original HeteroFusion macro
intervals summarize variation across task means. Intervals crossing zero
leave the effect direction uncertain. For donor checks, training settings, and paired diagnostics, see Appendix Sections~\ref{supp:app:wrongsource}--\ref{supp:app:reproduction} and~\ref{app:arxiv-hf}--\ref{app:arxiv-routes}.

\section{Attribution Results}
\label{sec:empirical-manifestations}

\subsection{Target Replay and Source Dependence}

We first audit HeteroFusion~\cite{chen2026can}, whose P3 route combines a
source adapter with target replay and recipient-side construction. The
primary matrix uses rank-8 LoRAs with Qwen2.5-7B-Instruct as the source
and Llama-3.1-8B-Instruct as the recipient on NYT~\cite{riedel2010nyt},
CoNLL04~\cite{roth2004conll}, FindVehicle~\cite{guan2024findvehicle},
and FabNER~\cite{kumar2022fabner}. CoNLL04 and FindVehicle additionally test
Llama$\rightarrow$Qwen and Qwen$\rightarrow$Mistral. Every source
intervention fixes the target model, target subset, reader, constructor,
optimizer, evaluator, and paired run. The across-task audit additionally
covers ADE~\cite{gurulingappa2012ade}, CoNLL2003~\cite{sang2003conll},
MIT-Movie~\cite{liu2013asgard}, NYT11~\cite{hoffmann2011nyt11},
SciERC~\cite{luan2018scierc}, SemEval-2010 Task 8~\cite{hendrickx2010semeval},
and TweetNER7~\cite{ushio2022tweetner7}.

\begin{figure}[!t]
    \centering
    \includegraphics[width=\columnwidth]{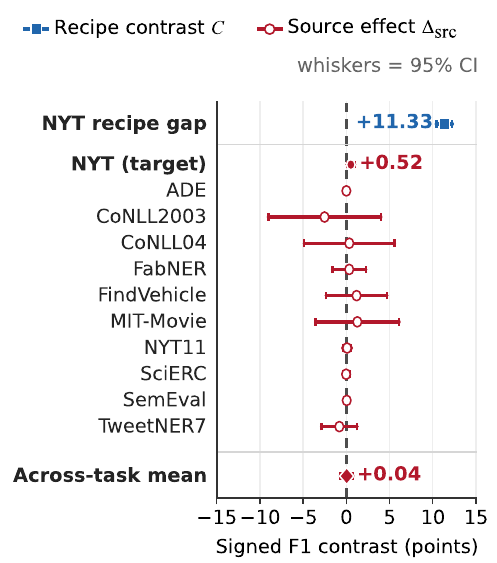}
    \caption{Across-task source-content audit. Blue shows
    the NYT recipe contrast $C=\mathrm{Ctor}-\mathrm{Target}$; red shows
    fixed-arm Correct--wrong effects across eleven tasks, with
    the diamond denoting their mean and whiskers 95\% CIs.
    These are not task-specific fusion runs or additive contrasts.}
    \label{fig:offtarget-attribution}
\end{figure}

Figure~\ref{fig:offtarget-attribution} compares the fixed NYT-trained
Correct and task-mismatched Qwen$\rightarrow$Llama arms across eleven
evaluation tasks. The task-level source-content effects remain centered
near zero, with a mean of $+0.04$ F1 and a 95\% interval of
[$-0.65$, $0.73$].
This contrasts with the descriptive $+11.33$ F1 NYT recipe gap. These
fixed-endpoint evaluations test whether source identity leaves a
task-selective signature beyond NYT; they are not eleven independently
trained transfer runs.

\begin{table*}[!t]
\centering
{\small
\setlength{\tabcolsep}{2.4pt}
\renewcommand{\arraystretch}{1.08}
\begin{tabular}{@{}llrrrrrrrr@{}}
\toprule
Direction & Task
& Target & Ctor & Correct & Near & Far & None
& $\Delta_{\rm src}$ & Gap \\
\midrule
\multicolumn{10}{@{}l}{\emph{Four-task Qwen$\rightarrow$Llama decomposition}}\\
Q$\rightarrow$L & NYT
& $60.81{\pm}0.41$ & $72.15{\pm}0.23$
& $74.22{\pm}0.14$ & $73.72{\pm}0.55$
& $73.49{\pm}0.06$ & $72.79{\pm}0.35$
& $+0.50{\pm}0.69$ & $+11.33{\pm}0.21$ \\
Q$\rightarrow$L & CoNLL04
& $59.86{\pm}0.99$ & $70.80{\pm}0.79$
& $70.36{\pm}0.13$ & $71.62{\pm}0.21$
& $71.15{\pm}0.32$ & $69.92{\pm}0.71$
& $-1.26{\pm}0.29$ & $+10.94{\pm}1.19$ \\
Q$\rightarrow$L & FindVehicle
& $13.08{\pm}1.73$ & $15.80{\pm}2.59$
& $28.47{\pm}2.15$ & $26.92{\pm}3.57$
& $27.19{\pm}2.03$ & $27.11{\pm}1.33$
& $+1.55{\pm}5.33$ & $+2.72{\pm}4.03$ \\
Q$\rightarrow$L & FabNER
& $75.16{\pm}0.15$ & $85.83{\pm}0.12$
& $87.29{\pm}0.06$ & $87.32{\pm}0.18$
& $87.27{\pm}0.02$ & $86.45{\pm}0.05$
& $-0.03{\pm}0.24$ & $+10.67{\pm}0.06$ \\
\midrule
\multicolumn{10}{@{}l}{\emph{Cross-direction and cross-family checks}}\\
L$\rightarrow$Q & CoNLL04
& $59.02{\pm}1.29$ & -- & $69.47{\pm}1.14$
& $69.17{\pm}0.65$ & -- & --
& $+0.30{\pm}1.78$ & -- \\
L$\rightarrow$Q & FindVehicle
& $41.79{\pm}3.24$ & -- & $20.14{\pm}3.88$
& $21.84{\pm}3.55$ & -- & --
& $-1.70{\pm}2.95$ & -- \\
Q$\rightarrow$M & CoNLL04
& $62.67{\pm}0.23$ & -- & $68.06{\pm}0.57$
& $70.05{\pm}0.84$ & -- & --
& $-1.99{\pm}1.13$ & -- \\
Q$\rightarrow$M & FindVehicle
& $27.81{\pm}2.30$ & -- & $26.32{\pm}4.74$
& $26.06{\pm}3.18$ & -- & --
& $+0.26{\pm}4.68$ & -- \\
\bottomrule
\end{tabular}\par}
\caption{HeteroFusion matched-attribution matrix.
Values are mean official F1 $\pm$ SE over three paired seeds.
$Q$, $L$, and $M$ abbreviate Qwen, Llama, and Mistral;
$\Delta_{\rm src}$ is Correct minus Near, and Gap is Ctor minus Target.}
\label{tab:task-specific-matrix}
\end{table*}

\begin{figure*}[!t]
\centering
\includegraphics[width=0.98\textwidth]
{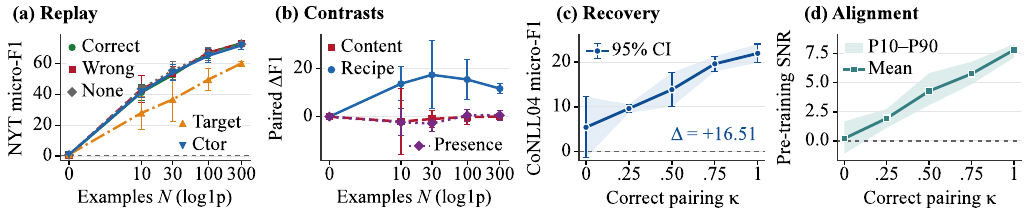}
\caption{NYT replay (a--b) and CoNLL04 activation pairing (c--d). Whiskers show 95\% CIs. $\mathrm{Presence}=\mathrm{Correct}-\mathrm{None}$.}
\label{fig:route-interventions}
\end{figure*}

Table~\ref{tab:task-specific-matrix} separates six operational arms.
\emph{Target} is the target-only baseline. \emph{Ctor} is a separately
trained constructor with source content zeroed. It uses the same
$N=300$ replay subset, constructor architecture, optimizer, and
nominal training budget as Correct/Near/Far. \emph{Correct} uses the
task-matched source adapter, while \emph{Near} and \emph{Far} replace it
with trained, same-family, rank-matched wrong-task adapters. Their mapping
is fixed before evaluation: Near preserves the task/output family
(NYT--CoNLL04 or FindVehicle--FabNER), whereas Far crosses relation
extraction and entity typing. All pass the same own-task validity gate.
\emph{None} also zeros source content. Both no-source controls retain
the target anchor context. None keeps the target writer initialization
and rectified distribution matching (RDM). Ctor uses zero base writer
weights for the constructed blocks and disables RDM.

Across the four Qwen$\rightarrow$Llama tasks, Correct exceeds Near by
$+0.19$ macro F1 (95\% CI across task means [$-1.67$, 2.05]).
Correct exceeds Far by $+0.31$ macro F1 and None by $+1.02$ F1
[0.27, 1.76].

The complete Correct route is $+12.86$ macro F1 above Target. The
descriptive Ctor--Target gap is $+8.92$ macro F1 [2.33, 15.50].
Ctor and Target also differ in parameter count and update budget.
In a separate CoNLL04 control with matched updates and similar parameter
counts, Small Ctor--writer gave $+2.16$ F1 (training-seed 95\% CI
[$-1.66$, 5.97]) on the overlap-filtered test set. The direction checks
give macro Correct--Near contrasts of $-0.70$ F1 for Llama$\rightarrow$Qwen
and $-0.86$ for Qwen$\rightarrow$Mistral.

In a separate five-seed cohort, the signed mean Correct--Near
difference across the four fixed tasks was $-0.12$ F1 (training-seed
95\% CI [$-1.62$, 1.39]), within the prespecified $\pm2$ F1 margin
(TOST $p=0.0127$).

The NYT replay sweep in Figure~\ref{fig:route-interventions}(a,b) uses
runs separate from those in Table~\ref{tab:task-specific-matrix}, with
fixed update counts within each arm at positive replay budgets.
Constructor F1 rises from 1.01 at $N=0$ to 71.90 at $N=300$, a gain of
$70.89$ F1. In contrast, $\Delta_{\rm src}$ is $-2.03$, $-0.94$,
$-0.10$, and $+0.03$ over the four positive budgets, with every paired
interval including zero. Realized performance therefore grows sharply
with target information without a corresponding increase in the
task-matched source advantage.

\subsection{Parameter-Only and Post-Training Audits}

LoRASuite~\cite{li2025lorasuite} uses a fixed
MiniCPM-S-1B$\rightarrow$MiniCPM-2B route on GSM8K~\cite{cobbe2021gsm8k}
and SVAMP~\cite{patel2021svamp}. Let $B$
denote the recipient, $P$ the transformed initialization without target
lightweight fine-tuning (LFT), $S$ the default initialization followed
by LFT, and $F$ the transformed initialization followed by the identical
LFT. The $S$ and $F$ arms share the same 100-example target subset,
order, optimizer, schedule, and 21-step final-checkpoint rule. Because
the transformation uses activation and CKA information, $P$ is a P1
endpoint and the LFT arms are P3. The matched $F-S$ comparison isolates
the incremental contribution of transformed initialization under
identical target-side training; it is a route decomposition rather than
a direct estimate of $\Delta_{\rm src}$.

TransFusion~\cite{rinaldi2025transfusion} supplies an independent P0
route across different-pretraining ViT-B/16 basins. It compares the
target base $B$, a correctly transported DTD~\cite{cimpoi2014dtd} task
vector $C$, and a transported EuroSAT~\cite{helber2019eurosat} vector $W$.
The recipient, released re-basin, vector scale $\alpha=1$, preprocessing,
prompt ensemble, and evaluator are fixed. No calibration data, target
examples, or recipient training are used. Unlike the LoRASuite
decomposition, the $C-W$ comparison is a direct matched-source contrast
at this endpoint.

\begin{table}[!t]
\centering
{\small
\setlength{\tabcolsep}{2.4pt}
\renewcommand{\arraystretch}{1.04}
\begin{tabular}{@{}lrrrrr@{}}
\toprule
Arm & Primary & Bal. & Macro-F1 & Parse & $\#\mathrm{out}$ \\
\midrule
\multicolumn{6}{@{}l}{\emph{LoRASuite: 2,191 paired items}}\\
$B$ recipient       & 47.70 & 44.19 & 28.66 & 100.00 & 569 \\
$P$ transformed     & 48.32 & 44.54 & 28.70 & 100.00 & 572 \\
$S$ target LFT      & 52.49 & 48.86 & 34.11 &  99.91 & 538 \\
$F$ full recipe     & 53.71 & 49.26 & 33.51 &  99.86 & 562 \\
\midrule
\multicolumn{6}{@{}l}{\emph{TransFusion: 1,873 leakage-cleaned items}}\\
$B$ target base     & 47.62 & 47.45 & 43.19 & 100.00 & 47 \\
$C$ correct DTD     & 47.20 & 47.02 & 42.22 & 100.00 & 47 \\
$W$ wrong EuroSAT   & 47.25 & 47.08 & 42.69 & 100.00 & 47 \\
\bottomrule
\end{tabular}\par}
\caption{Frozen endpoint decompositions.
Primary denotes task-macro exact-answer accuracy for LoRASuite and DTD
top-1 accuracy for TransFusion. Other metrics are percentages except
$\#\mathrm{out}$.}
\label{tab:frozen-endpoints}
\end{table}

\begin{table}[!t]
\centering
{\small
\setlength{\tabcolsep}{4.2pt}
\renewcommand{\arraystretch}{1.04}
\begin{tabular}{@{}lcr@{}}
\toprule
Method & Route & F1 \\
\midrule
Llama base                  & Base  & 2.10 \\
Base-SVD transport          & P0    & 1.90 \\
Frozen-$A$ + LS-$B$         & Diag. & 2.12 \\
Learned $\Delta W$ map      & P0    & 6.27 \\
Random-core placebo         & Null  & 2.71 \\
\midrule
Dynamic-F                   & P1    & 20.24 \\
Direct target LoRA          & P3    & 61.19 \\
HeteroFusion                & P3    & 72.44 \\
\bottomrule
\end{tabular}\par}
\caption{Functional scale on the local CoNLL04 endpoint.
The upper rows are static constructions and matched references; the
lower rows are trained-route references.}
\label{tab:static-route-ladder}
\end{table}

The LoRASuite full recipe improves primary accuracy by $+6.01$ points
over the recipient [3.77, 8.16], while target LFT from the default
initialization already recovers $+4.79$ points [2.58, 6.96].
Transformed initialization alone contributes $+0.63$ points
[$-0.21$, 1.46], and its incremental contribution under identical LFT
is $+1.22$ points [$-0.19$, 2.68]. These paired test-item intervals show
that the full route is useful, while neither isolated initialization
contrast has a detectable advantage. This decomposition does not estimate
a correct-versus-wrong source effect.

For TransFusion, the correct DTD vector differs from the target base by
$-0.43$ points [$-1.17$, 0.37] and from the wrong EuroSAT vector by
$-0.05$ points [$-0.96$, 0.85]. All three endpoints retain full parse
rate, predict all 47 classes, and produce distinct parameter hashes.
The transported correct-task vector therefore provides no detectable
functional advantage on this P0 endpoint.

We next test whether target-relevant function appears in local static
parameter constructions before endpoint target training. Direct and
Base-SVD transport use only source updates and corresponding base-weight
coordinates. Frozen-$A$+LS-$B$ fixes a source-derived LoRA factor and
solves its best-fitting complementary factor against a target reference.
The learned $\Delta W$ map fits source-to-target update correspondences
on separate static expert pairs and is evaluated on a held-out pair; its
random-core placebo preserves the same bases while randomizing the
task-bearing core.

For direct or predicted updates, we measure the Frobenius cosine between
the installed or predicted recipient increment and a matched target-task
reference. The statistic-matched random RMS floor is
$1/\sqrt{d_{\rm out}d_{\rm in}}$. Table~\ref{tab:static-route-ladder}
places the resulting functional scores beside trained route references.
These frozen probes test standalone target-relevant function, not whether
the same parameters become useful after subsequent target training; they
are not estimates of the direct correct-versus-wrong effect used in
HeteroFusion or TransFusion.

Base-SVD and Frozen-$A$+LS-$B$ remain at the recipient floor. The learned
map reaches 6.27 F1 and a held-out predicted cosine of 0.0026: its
geometric signal is above the random floor but functionally weak.
Activation-mediated and target-trained references operate at a
substantially higher functional scale.

\begin{figure*}[!t]
\centering
\includegraphics[width=0.98\textwidth]
{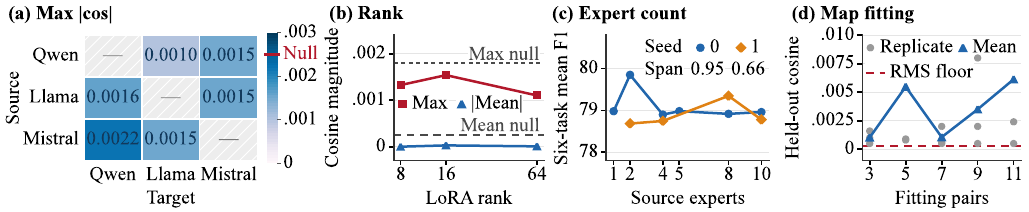}
\caption{Static parameter probes (a, b, d) and trained fusion (c). All six mean cosines in (a) are near zero.}
\label{fig:static-robustness}
\end{figure*}

Figure~\ref{fig:static-robustness} broadens these static-route checks.
Direct transport remains near its matched null across six directed
Qwen/Llama/Mistral pairs, including the equal-width
Llama$\leftrightarrow$Mistral pair. Increasing LoRA rank from 8 to 64
does not recover cross-family increment alignment, and increasing
map-fitting pairs from 3 to 11 leaves held-out predicted cosine small.
Panel (c) separately varies source-expert count in a trained
construction; its nearly flat score is included as a scale diagnostic
rather than a P0 result.

\subsection{Source Dependence with Richer Carriers}

Dynamic-F exposes input-conditioned layer-28 activations. Paired runs fix the
target, 300 unlabeled inputs, rank-8 LoRA, 200 steps, and evaluator. Correct
Qwen activations are task-, sample-, and token-aligned; controls change task,
sample pairing, token order, or remove the source. No target labels are used.

\begin{table}[!t]
\centering
{\small
\setlength{\tabcolsep}{1.4pt}
\renewcommand{\arraystretch}{1.05}
\begin{tabular}{@{}llrrl@{}}
\toprule
Dir. & Task & Correct & Control & $\Delta$ [95\% CI] \\
\midrule
Q$\rightarrow$L & CoNLL04
& 20.24 & \shortstack[r]{8.42\\S-shuf.}
& $+11.82$ [3.61, 20.03] \\
Q$\rightarrow$L & FabNER
& 0.12 & \shortstack[r]{21.27\\No-src}
& $-21.15$ [$-22.33$, $-19.97$] \\
L$\rightarrow$Q & CoNLL04
& 14.24 & \shortstack[r]{14.05\\Reg.-max}
& $+0.20$ [$-0.41$, 0.80] \\
\bottomrule
\end{tabular}\par}
\caption{Setting dependence of paired activations.
Values are means over three paired seeds with paired 95\% intervals.
S-shuf. denotes sample shuffling, No-src removes source activations, and
Reg.-max is the maximum over the registered controls.}
\label{tab:dynamic-correspondence}
\end{table}

On Qwen$\rightarrow$Llama CoNLL04, correct pairing exceeds the strongest
control by $+11.82$ F1 [3.61, 20.03] on average across three runs.
The mean advantages over the wrong-task source and no-source control
are $+19.12$ and $+18.78$ F1, respectively. FabNER is negative and
reverse CoNLL04 inconclusive, so the positive case is setting-specific.
In a separate FabNER rebuild, both source conditions showed repetitive
outputs. Removing the mapping intercept improved the wrong-source mean
while the correct-source mean remained low. The original failure remains
unexplained.

Figure~\ref{fig:route-interventions}(c,d) varies
$\kappa\in\{0,.25,.50,.75,1\}$ while preserving the activation multiset and
cycling the remaining rows. Mean F1 rises from 5.44 to 21.95, with a
paired endpoint effect of $+16.51$ [8.01, 25.01]. Alignment SNR has
the same order.

For a fixed activation cache, relabeling-invariant fixed-count shuffling
gives an expected centered cross-covariance of $\alpha_{m,n}$ times
the unshuffled cross-covariance. In a separate cache of 300 paired
absolute activations, general derangements of the unmatched rows gave
mean attenuation within $0.0027$ of $\alpha_{m,n}$ at all tested pairing
levels. At full pairing, the operator-norm discrepancy from a held-out
covariance exceeded its rank-eight singular gap.

For the fixed Trans-LoRA P2 endpoint~\cite{wang2024translora}, the correct NYT
teacher gains $+42.39$ F1 over the recipient and $+36.10$ over a matched wrong
teacher under identical inputs and optimization. With newly generated
teacher outputs held fixed, the mean Correct--Wrong gap across three
student training seeds was $+37.07$ F1 (95\% CI [36.58, 37.55]).

\section{Related Work}

Task arithmetic and tangent-space or latent-space merging reuse updates under a
shared or learned coordinate system~\cite{ilharco2023editing,ortizjimenez2023tangent,soro2026lsmerge}.
Heterogeneous methods instead reconstruct, project, align, or re-basin updates
across model families~\cite{chen2026can,xia2025cross,cui2026transport,li2025lorasuite,rinaldi2025transfusion}.
Activations, teacher outputs, and target replay expose different carriers, so
their successes support route-specific recovery rather than one parameter-only
mechanism~\cite{wang2024translora,wan2024knowledge,wan2024fusechat}.

Representation coordinates are identifiable only relative to an admitted
transformation class~\cite{roeder2021linear,gao2026contrastive}. Related
unknown-correspondence work shows that global point-cloud structure can recover
maps despite shuffled rows~\cite{slawski2020partially,zhang2020unlabeled,ota2026finite};
our P1 theory instead gives a fixed-design upper bound and, for the centered
hidden-cycle Gaussian model, an all-estimator weak-signal phase transition.
Its likelihood analysis builds on cycle-moment and broken-sample tools, while
specializing them to fixed-count centered carrier recovery
~\cite{k2022detecting,elimelech2023phase,bai2005broken,diaconis2014unseparated}.

Prior work tests PEFT portability across hosts against scratch or random
controls~\cite{sabry-belz-2024-assessing}, while APPEAL finds homogeneous LoRA
reuse insensitive to adapter identity or values~\cite{liu2026appeal}.
We audit heterogeneous routes containing an intervening constructor or
mapping, use trained wrong-task sources as counterfactuals, and separately
compare recovery from $S$, $Z_r$, and $(S,Z_r)$. We therefore study
responsibility for observed gain rather than proposing another transfer
mechanism.

\section{Conclusion}

We frame heterogeneous transfer as carrier-conditional attribution,
separating parameter-only from route-assisted recovery. Across six routes,
gains can survive source replacement or arise from target-side controls,
while static constructions remain weak. Dynamic-F and Trans-LoRA
nevertheless show setting-specific source dependence through activations
or teacher behavior. These findings apply to the audited tasks, model
directions, and donors. Portability claims should identify the carrier
and show a task-matched source advantage.

\bibliography{refs}
\clearpage
\renewcommand{\thesection}{S\arabic{section}}
\renewcommand{\thesubsection}{\thesection.\arabic{subsection}}
\renewcommand{\thesubsubsection}{\thesubsection.\arabic{subsubsection}}
\renewcommand{\theequation}{S\arabic{equation}}
\renewcommand{\thefigure}{S\arabic{figure}}
\renewcommand{\thetable}{S\arabic{table}}
\renewcommand{\thetheorem}{S\arabic{theorem}}
\renewcommand{\thealgorithm}{S\arabic{algorithm}}
\setcounter{secnumdepth}{2}

\renewcommand{\topfraction}{0.95}
\renewcommand{\bottomfraction}{0.90}
\renewcommand{\textfraction}{0.04}
\renewcommand{\floatpagefraction}{0.80}
\renewcommand{\dbltopfraction}{0.95}
\renewcommand{\dblfloatpagefraction}{0.80}
\setlength{\textfloatsep}{10pt plus 2pt minus 2pt}
\setlength{\floatsep}{8pt plus 2pt minus 2pt}
\setlength{\dbltextfloatsep}{10pt plus 2pt minus 2pt}
\setlength{\dblfloatsep}{8pt plus 2pt minus 2pt}
\makeatletter
\setlength{\@fptop}{0pt}
\setlength{\@fpsep}{10pt}
\setlength{\@fpbot}{0pt plus 1fil}
\setlength{\@dblfptop}{0pt}
\setlength{\@dblfpsep}{10pt}
\setlength{\@dblfpbot}{0pt plus 1fil}
\makeatother

\setcounter{section}{0}
\setcounter{subsection}{0}
\setcounter{equation}{0}
\setcounter{figure}{0}
\setcounter{table}{0}
\setcounter{algorithm}{0}
\setcounter{theorem}{0}

\section*{Technical Appendix}

\section{Scope of the Appendix}
Sections S2--S11 give the recovery results and their proofs. Sections S12--S26 describe the transfer protocols, controls, and results. Sections S27--S29 give additional derivations and route-specific experiments.

\begin{figure}[!hb]
\centering
\includegraphics[viewport=4 15 257 195,clip,width=0.94\columnwidth]{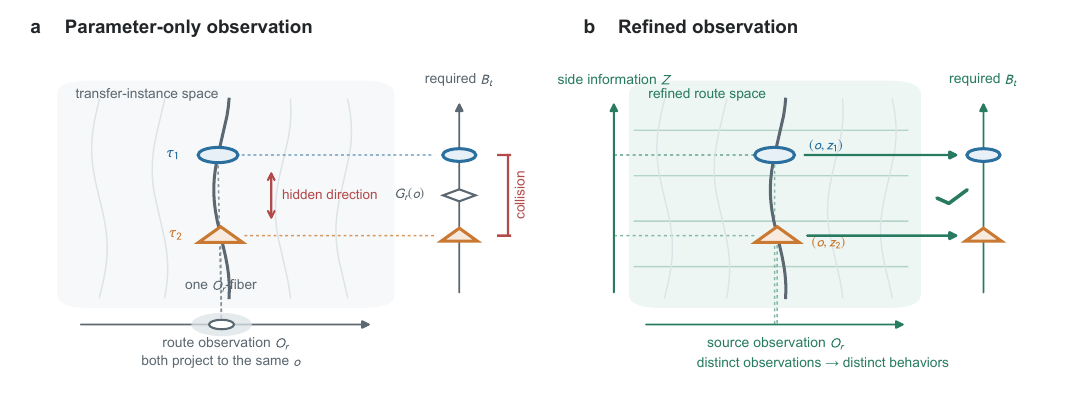}\par\smallskip
\includegraphics[viewport=262 15 515 195,clip,width=0.94\columnwidth]{appendix_figures/route_factorization_nature.pdf}
\caption{\textbf{Carrier-conditional interpretation of heterogeneous transfer.}
The source carrier $S$ and route information $Z_r$ may be sufficient jointly,
marginally, or neither.  Full-method success alone does not determine whether
the source parameter object is portable or necessary conditional on the
route.}
\label{supp:fig:supp-route-factorization}
\end{figure}

Figure~\ref{supp:fig:supp-route-factorization} illustrates how two task worlds with the same source observation can be distinguished by an additional carrier. The evidence is organized around three distinct questions.  A
\emph{full-route gain} asks whether a complete method improves the recipient.
A \emph{source-attribution audit} asks whether task-matched source content is
better than a structurally matched wrong source under a fixed route.  A
\emph{parameter-only portability} claim additionally requires that the useful
dependence occur through a static P0 route.  Direct audits, route
decompositions, and boundary/null probes therefore report different
estimands; no effect sizes are pooled across systems.

\section{Carrier-Conditional Heterogeneous Transferability}
\label{supp:sec:parameter-sufficiency}

\paragraph{Running example.}
Consider transferring a Qwen NER LoRA into a Llama recipient. Here $S$ is the
trained Qwen LoRA, $Z_r$ is auxiliary route information such as activations,
teacher outputs, or target replay, and $B_t$ is the desired Llama NER behavior.
Thus $S$ and $Z_r$ are observations, whereas $B_t$ is the behavior to recover.
The question is whether $S$, $Z_r$, or both can recover it.

\paragraph{Task worlds, carriers, and routes.}
Let $\mathcal T$ be a declared class of heterogeneous transfer worlds. For
$\tau\in\mathcal T$, separate the common transfer context $C(\tau)$, the
proposed task-bearing source carrier $S(\tau)$, and the auxiliary information
$Z_r(\tau)$ admitted by route $r$. The context contains the recipient
checkpoint, architecture metadata, and fixed protocol information; $S$ may be
a LoRA adapter or task vector; and $Z_r$ may contain activations, teacher
behavior, or target replay. Suppressing the common context, define
$O_S=(C,S)$, $O_Z=(C,Z_r)$, and $O_{S,Z}=(C,S,Z_r)$. P0 admits static objects
only; P1 adds calibration inputs or paired activations, P2 adds source
behavior, and P3 adds target examples or labels. These levels order
information access, not recipient-side computation.

Formally, let $B_t:\mathcal T\rightarrow(\mathcal Y_t,d_t)$ be the required
recipient behavior. For any observation $X$, let
$\mathcal F_X(x)=\{\tau:X(\tau)=x\}$ and define
\begin{equation}
 R_X^\star:=\sup_{x\in X(\mathcal T)}\inf_{y\in\mathcal Y_t}
 \sup_{\tau\in\mathcal F_X(x)}d_t(y,B_t(\tau)).
 \label{supp:eq:carrier-risk}
\end{equation}
Write $R_S^\star$, $R_Z^\star$, and $R_{S,Z}^\star$ for the three observations
above. They are optimal recovery boundaries over $\mathcal T$, not empirical
scores.

\textbf{Lemma 1 (Functional factorization).}
$R_X^\star=0$ exactly when $B_t$ is constant on every nonempty $X$-fiber,
equivalently when $B_t=G_X\circ X$ on $\mathcal T$. Moreover,
\begin{equation}
 R_X^\star\ge\frac12\sup_x
 \operatorname{diam}B_t(\mathcal F_X(x)).
 \label{supp:eq:fiber-bound}
\end{equation}
This factorization and triangle-inequality bound are proof tools for the
carrier comparison below.

\textbf{Theorem 1 (Carrier-conditional heterogeneous transfer).}
For fixed $C$, $S$, and $Z_r$,
\begin{equation}
 R_{S,Z}^\star\le\min\{R_S^\star,R_Z^\star\}.
 \label{supp:eq:carrier-monotonicity}
\end{equation}
The risk relations characterize five heterogeneous-transfer claims:
\begin{enumerate}
 \item \emph{Parameter-only portability:} $R_S^\star=0$.
 \item \emph{Assisted recovery without parameter portability:}
 $R_{S,Z}^\star=0<R_S^\star$.
 \item \emph{Source-essential assisted transfer:}
 $R_{S,Z}^\star=0<R_Z^\star$.
 \item \emph{Side-information reconstruction or bypass:} $R_Z^\star=0$.
 \item \emph{Unresolved route:} $R_{S,Z}^\star>0$.
\end{enumerate}
Items 2 and 3 can coincide: if both marginal risks are positive but the joint
risk is zero, the carriers are complementary. In Item 3, some fixed
$(C,Z_r)$-fiber requires different behaviors, so every exact joint decoder
must vary with $S$ there. In Item 4, an exact decoder exists that ignores $S$.
The conditional ideal values
\begin{equation}
 V_{S\mid Z}^\star=R_Z^\star-R_{S,Z}^\star,
 \qquad
 V_{Z\mid S}^\star=R_S^\star-R_{S,Z}^\star
 \label{supp:eq:conditional-values}
\end{equation}
are nonnegative. A positive $V_{S\mid Z}^\star$ means that $S$ removes
worst-fiber recovery error remaining after $Z_r$ is known; a zero value can
still mask improvements on nonmaximal fibers.

\emph{Proof.}
Every joint fiber lies inside both corresponding marginal fibers, proving the
risk inequality. Lemma~1 turns each zero-risk relation into the stated exact
recovery, necessity, or bypass claim. \hfill$\square$

The theorem separates three questions that a final score conflates:
full-route recoverability concerns $R_{S,Z}^\star$, P0 portability concerns
$R_S^\star$, and source necessity after assistance concerns whether
$R_Z^\star$ remains positive. The experiments do not estimate these risks.

\paragraph{Linear conditional carrier value.}
Let fixed finite-dimensional Hilbert spaces share a latent task direction
$h\in\mathcal H$. It induces source observation $A_sh$, auxiliary observation
$Zh$, and required target effect $A_th$; write
$C_{S,Z}h=(A_sh,Zh)$. For unrestricted linear decoders,
\begin{align}
 \epsilon_S^\star
 &=\inf_T\|A_t-TA_s\|_{\rm op}
 =\|A_tP_{\ker A_s}\|_{\rm op},\nonumber\\
 \epsilon_Z^\star
 &=\inf_T\|A_t-TZ\|_{\rm op}
 =\|A_tP_{\ker Z}\|_{\rm op},\nonumber\\
 \epsilon_{S,Z}^\star
 &=\inf_T\|A_t-TC_{S,Z}\|_{\rm op}
 =\|A_tP_{\ker A_s\cap\ker Z}\|_{\rm op}.
 \label{supp:eq:linear-carrier-residuals}
\end{align}
For any observation operator $X$, its kernel gives the lower bound and
$A_tX^\dagger$ attains it. Hence
\begin{equation}
 V_{S\mid Z}^{\rm lin}:=\epsilon_Z^\star-\epsilon_{S,Z}^\star\ge0.
 \label{supp:eq:linear-conditional-value}
\end{equation}
A positive value certifies that $S$ reduces the worst-case target-relevant
residual beyond $Z$; zero can mask improvements in nonmaximal directions.
Stacking donors gives
$\epsilon_{S_{1:k}}^\star=\|A_tP_{\cap_i\ker A_{s_i}}\|_{\rm op}$, so donors
help only through complementary directions. The same formula applies to local
Jacobian observations in a declared common function space, but then describes
a tangent neighborhood, not a global training trajectory~\cite{jacot2018ntk}.

\paragraph{Fixed-count P1 correspondence.}
Dynamic-F fixes $m$ paired rows and strictly deranges the rest
($n-m=0$ or $n-m\ge2$). Let
$H_n=I_n-\mathbf1\mathbf1^\top/n$, let $P$ denote this permutation, and put
\begin{equation}
 \alpha_{m,n}=\frac{m-1}{n-1}
 =\frac mn-\frac{1-m/n}{n-1}.
 \label{supp:eq:fixed-alpha}
\end{equation}
For independent centered variance-one $K$-sub-Gaussian latent and noise
coordinates and a data-independent fixed $P$, write
$X=PUA_s^\top+E_s$, $Y=UA_t^\top+E_t$,
$M=A_sA_t^\top$, $D=d_s+d_t+\log(2/\delta)$,
$q_n=\sqrt{D/(n-1)}+D/(n-1)$, and
$\widehat C_P=(n-1)^{-1}X^\top H_nY$.

\textbf{Theorem 2 (Fixed-count correspondence recovery).}
For every such fixed $P$ with $\operatorname{tr}P=m$,
\begin{align}
 \mathbb E\widehat C_P&=\alpha_{m,n}M,
 \label{supp:eq:correspondence-expectation}\\
 \|\widehat C_P-\alpha_{m,n}M\|_{\rm op}
 &\le cK^2L_sL_tq_n=: \varepsilon_n,
 \label{supp:eq:correspondence-concentration}
\end{align}
with probability at least $1-\delta$, where $L_s,L_t$ collect loading and
noise scales.
If $M$ has rank-$r$ singular gap $\gamma_r>0$, $\alpha_{m,n}\ne0$, and
$\varepsilon_n\le|\alpha_{m,n}|\gamma_r/2$, then
\begin{equation}
 \max_{j\in\{s,t\}}
 \|\sin\Theta(\widehat{\mathcal U}_j,\mathcal U_j)\|_{\rm op}
 \le\frac{2\varepsilon_n}{|\alpha_{m,n}|\gamma_r}.
 \label{supp:eq:correspondence-scaling}
\end{equation}
The expectation uses $\operatorname{tr}(P^\top H_n)=m-1$; Hanson--Wright and
Wedin yield the remaining claims~\cite{rudelson2013hanson,wedin1972perturbation}.
To close an upper and lower bound in one experiment, specialize to centered
Gaussian raw pairs and a randomized version of the implemented corruption
family: $P$ has $m$ fixed points and one cycle on the complement, is unobserved,
and induces a row-space orthogonal map $O_P$. Conditional cross-covariance is
$O_P\otimes M$.

\textbf{Theorem 3 (Hidden-cycle quotient phase transition).}
Let $N=n-1$, $M=\gamma uv^\top$, and $0<\gamma\le1/2$. For universal constants,
write
$\ell_\vee=\max\{\sin^2\angle(\widehat u,u),
\sin^2\angle(\widehat v,v)\}$.
Let $\mathfrak R_\vee$ denote its minimax risk, with the infimum over
estimators and the supremum over $u,v$ and $P\in\mathcal C_{n,m}$.
\begin{equation}
 N\alpha_{m,n}^2\gamma^2+n\gamma^4\lesssim d_s+d_t
 \quad\Longrightarrow\quad \mathfrak R_\vee\gtrsim1.
 \label{supp:eq:hidden-cycle-lower-main}
\end{equation}
Conversely, the spectral estimator in Theorem~2 attains any fixed target angle
once $|\alpha_{m,n}|\gamma$ exceeds a constant multiple of $q_n$. Thus, when
$d_s+d_t\lesssim N$ and $n\gamma^4$ is below a sufficiently small multiple of
$d_s+d_t$, the same centered raw-pair experiment has the matching threshold
\begin{equation}
 N\alpha_{m,n}^2\gamma^2\asymp d_s+d_t.
 \label{supp:eq:hidden-cycle-threshold-main}
\end{equation}
The proof integrates the exact Gaussian likelihood over the hidden cycle. Its
$\chi^2$ second moment is controlled by the agreement overlap of two
fixed-count cycles; transposition bounded differences give the
$N\alpha^2\gamma^2+n\gamma^4$ exponent, followed by projective-sphere Fano
packing. The $n\gamma^4$ term records higher-order rematching information and
is why the matching claim is explicitly weak-signal. The appendix gives the
derivation, deterministic envelope sharpness, and local Fisher comparison
~\cite{k2022detecting,elimelech2023phase,jiao2026broken,cai2018rateoptimal,degroot1980broken}.

The estimand is quotient-valued. A rank-$r$ factorization
$M=U_sKU_t^\top$ is unchanged under the right action
$(U_s,K,U_t)\mapsto(U_sQ_s,Q_s^\top KQ_t,U_tQ_t)$ for orthogonal
$Q_s,Q_t$; only $M$ and its Grassmann subspaces are identifiable when the route
identifies $M$; this uses standard fixed-rank quotient geometry
~\cite{absil2015lowrank}. After a declared known isometric embedding of $\mathcal U_t$
into a target function Hilbert space,
\begin{equation}
 \sup_{b\in\mathcal U_t,\ \|b\|\le B}
 \inf_{\widehat b\in\widehat{\mathcal U}_t}\|b-\widehat b\|
 =B\|\sin\Theta(\widehat{\mathcal U}_t,\mathcal U_t)\|_{\rm op};
 \label{supp:eq:functional-risk}
\end{equation}
and the oracle squared-loss approximation excess is its square. Varying only
the target projective carrier in Theorem~3 turns its lower bound into a
constant functional-risk obstruction below the corresponding target-dimension
threshold. These conclusions require the declared bridge and do not
automatically apply to F1 or training.

Theorems~2 and 3 analyze quotient recovery in a simplified correspondence
model: a fixed-design spectral rate and a weak-signal minimax threshold for its
Gaussian hidden-cycle specialization. Experiments instead provide
algorithm-level witnesses. Figure~\ref{fig:route-interventions}(c,d) varies the
paired-activation fraction and records Dynamic-F F1 and representation signal;
these do not estimate $\gamma_r$, subspace loss, $R_{S,Z}^\star$, or the exact
rate. The curve supports qualitative correspondence dependence, not numerical
verification of the minimax law. Other contrasts likewise do not estimate
$V_{S\mid Z}^\star$.

\section{Parameter-Sufficiency Proofs and Side-Information Models}
\label{supp:app:sufficiency-proofs}

\subsection{Functional factorization and fiber minimax}

\textbf{Detailed proof of Lemma~1 (factorization).}
If $B_t=G_r\circ O_r$ and $O_r(\tau_1)=O_r(\tau_2)=o$, then
$B_t(\tau_1)=G_r(o)=B_t(\tau_2)$, proving necessity. Conversely, suppose
$B_t$ is constant on each nonempty fiber. For $o\in O_r(\mathcal T)$,
choose any $\tau_o$ with $O_r(\tau_o)=o$ and define
$G_r(o)=B_t(\tau_o)$. Fiber constancy makes the definition independent of
the representative, so $B_t=G_r\circ O_r$ on $\mathcal T$. The factor is
initially defined only on the observation image. This set-theoretic argument
does not imply measurability, continuity, learnability, or membership in a
particular algorithm family.

\textbf{Detailed proof of Lemma~1 (fiber-radius bound).}
Let $S_r(o)=B_t(\mathcal F_r(o))$. For any candidate $y\in\mathcal Y_t$ and
any $y_1,y_2\in S_r(o)$, the triangle inequality gives
\[
d_t(y_1,y_2)
\le d_t(y_1,y)+d_t(y,y_2)
\le 2\sup_{z\in S_r(o)}d_t(y,z).
\]
Taking the supremum over $y_1,y_2$ and then the infimum over $y$ proves
Eq.~\eqref{supp:eq:fiber-bound}. The infimum in Eq.~\eqref{supp:eq:carrier-risk} need not
be attained. The bound need not be tight: in the Euclidean plane, an
equilateral triangle of side one has diameter one but Chebyshev radius
$1/\sqrt{3}>1/2$.

\textbf{Injective-observation caveat.}
On a finite audit set, raw parameter observations may be injective. Exact set
factorization then exists as a lookup table even when it is unstable and does
not generalize. Equation~\eqref{supp:eq:stable-sufficiency} therefore carries the
scientifically relevant continuity requirement. Its metrics and modulus must
be declared independently of the evaluated pairs; choosing a large modulus
after observing the data would make the condition vacuous.

\subsection{Accuracy--stability tradeoff}

For completeness, call an observation stably sufficient when there is a
nondecreasing modulus $\omega$, continuous at zero with $\omega(0)=0$, such
that, for all declared task worlds,
\begin{equation}
d_t(B_t(\tau_1),B_t(\tau_2))
\le \omega\!\left(d_r(O_r(\tau_1),O_r(\tau_2))\right).
\label{supp:eq:stable-sufficiency}
\end{equation}

Let $A:O_r(\mathcal T)\rightarrow\mathcal Y_t$ be $L$-Lipschitz and write
$e_A(\tau)=d_t(A(O_r(\tau)),B_t(\tau))$. For every pair,
\begin{align}
d_t(B_t(\tau_1),B_t(\tau_2))
&\le e_A(\tau_1)+e_A(\tau_2)\nonumber\\
&\quad+L\,d_r(O_r(\tau_1),O_r(\tau_2)).
\end{align}
Therefore
\begin{align}
\sup_{\tau\in\mathcal T}e_A(\tau)
&\ge\frac12\sup_{\tau_1,\tau_2\in\mathcal T}
\Bigl[d_t(B_t(\tau_1),B_t(\tau_2))\nonumber\\
&\qquad-L\,d_r(O_r(\tau_1),O_r(\tau_2))\Bigr]_+.
\label{supp:eq:lipschitz-lower-bound}
\end{align}
The positive part is necessary. This is a necessary uniform-metric bound, not
an identity for squared loss, expected F1, or a post hoc empirical certificate.
Equation~\eqref{supp:eq:lipschitz-lower-bound} applies only to the declared metrics
and Lipschitz class.

\subsection{Finite-dimensional linear boundary}

Let $\mathcal H,\mathcal P_s,\mathcal P_t$ be finite-dimensional Hilbert
spaces with fixed norms, and let $A_s:\mathcal H\rightarrow\mathcal P_s$ and
$A_t:\mathcal H\rightarrow\mathcal P_t$ be linear maps on the same latent task
domain. If $A_t=TA_s$, then $A_sh=0$ implies $A_th=0$, so
$\ker A_s\subseteq\ker A_t$. Conversely, under this inclusion define
$\widetilde T(A_sh)=A_th$ on $\operatorname{range}(A_s)$. Kernel inclusion
makes $\widetilde T$ well defined, and finite dimensionality allows a linear
extension to all of $\mathcal P_s$.

For the residual identity, every unit $h\in\ker A_s$ obeys
$(A_t-TA_s)h=A_th$. Hence
\[
\|A_t-TA_s\|_{\mathrm{op}}
\ge\|A_tP_{\ker A_s}\|_{\mathrm{op}}.
\]
Taking $T_0=A_tA_s^\dagger$ and using
$A_s^\dagger A_s=P_{(\ker A_s)^\perp}$ gives
\[
A_t-T_0A_s=A_tP_{\ker A_s},
\]
which proves Eq.~\eqref{supp:eq:linear-carrier-residuals}. For a restricted linear family
$\mathcal G$,
\[
\inf_{T\in\mathcal G}\|A_t-TA_s\|_{\mathrm{op}}
\ge\epsilon_{\mathrm{unres}}^\star.
\]
The equality is therefore an optimistic unrestricted benchmark. Nonlinear
methods are governed by the fiber and stability statements rather than this
linear residual formula.

\textbf{Infinite-dimensional warning.}
On $\ell^2$, let $A_s=\operatorname{diag}(1,1/2,1/3,\ldots)$ and $A_t=I$.
Both kernels are zero, but no bounded $T$ satisfies $I=TA_s$; the required
diagonal entries grow without bound. In fact $TA_s$ is compact for bounded
$T$, and the identity is at operator-norm distance one from the compact
operators. Thus the finite-dimensional residual equality cannot be extended
using kernel inclusion alone.

\subsection{Side observations, multiple donors, and Bayes risk}

For a richer nonlinear observation $\widetilde O(\tau)=(O_r(\tau),Z(\tau))$,
every $\widetilde O$ fiber lies inside an $O_r$ fiber. The added observation can
therefore split an ambiguity into smaller conditional problems, but it need
not make their radii zero or yield a stable algorithm.

In the finite-dimensional linear model, let $Z:\mathcal H\rightarrow\mathcal Q$
be a side-observation operator and stack $Ch=(A_sh,Zh)$. Since
$\ker C=\ker A_s\cap\ker Z$, the unrestricted residual becomes
\begin{equation}
\inf_T\|A_t-TC\|_{\mathrm{op}}
=\left\|A_tP_{\ker A_s\cap\ker Z}\right\|_{\mathrm{op}}.
\label{supp:eq:side-observation-residual}
\end{equation}
For donors $A_{s_1},\ldots,A_{s_k}$ on the same latent domain, stacking their
outputs gives
\begin{equation}
\inf_T\left\|A_t-T(A_{s_1},\ldots,A_{s_k})\right\|_{\mathrm{op}}
=\left\|A_tP_{\cap_i\ker A_{s_i}}\right\|_{\mathrm{op}}.
\label{supp:eq:multidonor-residual}
\end{equation}
Equations~\eqref{supp:eq:side-observation-residual} and
\eqref{supp:eq:multidonor-residual} show that extra observations or donors help this
optimistic bound only when they expose complementary latent directions. These formulas require linear observations on a shared
domain; general labels, completions, and activations are covered by fiber
refinement unless a specific linearization is declared.

For an average-case counterpart, let $\tau$ be random under a declared world
distribution and let $Y=B_t(\tau)$ be square-integrable in a separable Hilbert
target space. Under squared Hilbert loss, conditional expectation is the
orthogonal projection onto functions measurable with respect to $O_r$, so,
with the infimum over measurable $G$,
\begin{equation}
\inf_G\mathbb E\|Y-G(O_r)\|^2
=\mathbb E\|Y-\mathbb E[Y\mid O_r]\|^2.
\label{supp:eq:bayes-residual}
\end{equation}
Conditioning additionally on $Z$ cannot increase this expected squared
residual. Equation~\eqref{supp:eq:bayes-residual} is not an identity for F1 or an
arbitrary functional metric.

\subsection{Local Jacobian, bounded factorization, and finite elements}

For a local specialization, place source and target outputs in a common
function Hilbert space $\mathcal H_\mu$ with a declared measure $\mu$. Let
\[
J_m:\mathcal P_m\rightarrow\mathcal H_\mu,\qquad
J_m^*:\mathcal H_\mu\rightarrow\mathcal P_m,\qquad
K_m=J_mJ_m^*.
\]
This is the function-space viewpoint underlying neural tangent kernel analyses
\cite{jacot2018ntk}. Take the source observation $A_sh=J_s^*h$ and the target
functional tangent response $A_t^{\mathrm{func}}h=K_th$; the latter avoids
identifying a final target behavior with one parameter-gradient vector. The
kernel condition $\ker J_s^*\subseteq\ker J_t^*$ is necessary, and is
sufficient for a linear factorization in finite-dimensional empirical tangent
spaces. It is equivalently
\[
\overline{\operatorname{range}(J_t)}
\subseteq\overline{\operatorname{range}(J_s)}.
\]
The common function space, measure, output correspondence, and closures are
essential. In general Hilbert spaces, this closure inclusion alone is not
sufficient for a bounded factorization; the Douglas conditions below are also
required. This is a local tangent statement, not a theorem about an entire
nonlinear fine-tuning trajectory.

In Hilbert spaces, stable bounded factorization requires more than kernel
inclusion. Douglas's classical theorem relates bounded factorization, range
inclusion, and operator majorization~\cite{douglas1966majorization}. Applied to
the adjoints of $A_t=TA_s$, the relevant domination has the form
\[
\operatorname{range}(A_t^*)\subseteq\operatorname{range}(A_s^*),
\]
equivalently,
\begin{align*}
A_t^*A_t&\preceq\lambda A_s^*A_s,\\
\|A_th\|^2&\le\lambda\|A_sh\|^2\quad\forall h.
\end{align*}
Our finite-dimensional corollary uses this structure only as context; its
exact residual identity is proved above rather than attributed to Douglas.

For the finite-element analogy, let $V_s,V_t$ be finite-dimensional subspaces
of a common physical Hilbert space with orthogonal projections $P_s,P_t$.
There exists $T$ with $P_t=TP_s$ for every physical state exactly when
$\ker P_s\subseteq\ker P_t$, equivalently $V_t\subseteq V_s$. For non-nested
spaces, source coefficients alone discard a target-visible component. Mesh
correspondence, overlap matrices, quadrature, or common samples are additional
observations; the analogy does not identify Transformer hidden states with
literal finite-element bases.

\section{Fixed-count centered correspondence}

Let $n\ge2$ and let $P\in\R^{n\times n}$ be any permutation matrix with exactly $m$ fixed
points.  The remaining $n-m$ indices may form an arbitrary strict derangement;
no randomness of $P$ is needed below.  A strict-derangement design exists only
when $n-m=0$ or $n-m\ge2$.  Put
\[
 \begin{aligned}
 H_n&=I_n-\tfrac1n\bm 1\bm 1^\top, \qquad \kappa=\tfrac mn,\\
 \alpha_{m,n}&=\frac{m-1}{n-1}=\kappa-\frac{1-\kappa}{n-1}.
 \end{aligned}
\]
The distinction between $\kappa$ and $\alpha_{m,n}$ is caused exactly by
empirical centering.

Let $Z\in\R^{n\times q}$ have independent, centered, variance-one entries.  Let
$A_s\in\R^{d_s\times q}$ and $A_t\in\R^{d_t\times q}$ be fixed
cross-architecture loading operators, and let $E_s,E_t$ be independent noise
matrices, also independent of $Z$.  We observe
\begin{equation}
 \begin{aligned}
 X&=PZA_s^\top+E_s, \qquad Y=ZA_t^\top+E_t,\\
 \widehat C_P&=\frac1{n-1}X^\top H_nY .
 \end{aligned}
 \label{supp:eq:model}
\end{equation}
Write $M=A_sA_t^\top$.

\begin{theorem}[Exact attenuation for every fixed design]
\label{supp:thm:fixed-expectation}
Under the centered independent-noise model in \eqref{supp:eq:model},
\begin{equation}
 \E\widehat C_P=\alpha_{m,n}M .
 \label{supp:eq:exact-attenuation}
\end{equation}
This identity holds for every deterministic permutation $P$ with
$\operatorname{tr}P=m$.  It also holds conditionally when $P$ is randomized
independently of $Z,E_s,E_t$; it does not average over the choice of the fixed
set or over the derangement on its complement.
\end{theorem}

\begin{proof}
Every permutation preserves $\bm 1$, so $PH_n=H_nP$.  For any deterministic
matrix $B$ and an isotropic independent-entry matrix $Z$,
$\E[Z^\top BZ]=\operatorname{tr}(B)I_q$.  Independence and centering remove all
terms containing $E_s$ or $E_t$.  Therefore
\[
 \E\widehat C_P
 =\frac1{n-1}A_s\E[Z^\top P^\top H_nZ]A_t^\top
 =\frac{\operatorname{tr}(P^\top H_n)}{n-1}M.
\]
Finally,
$\operatorname{tr}(P^\top H_n)=\operatorname{tr}P-
n^{-1}\bm1^\top P\bm1=m-1$.
\end{proof}

For the concentration statement, write $E_s=\sigma_sW_s$ and
$E_t=\sigma_tW_t$, where the entries of $Z,W_s,W_t$ are mutually independent,
centered, variance-one, and have sub-Gaussian norm at most $K$.  When
$\sigma_j=0$, set $E_j=0$ and omit $W_j$.  Define
\[
 L_s=(\lVert A_s\rVert_\op^2+\sigma_s^2)^{1/2},
 \qquad
 L_t=(\lVert A_t\rVert_\op^2+\sigma_t^2)^{1/2}.
\]

\begin{theorem}[Fixed-permutation operator concentration]
\label{supp:thm:fixed-concentration}
There is a universal $c>0$ such that, for every fixed $P$ above and every
$0<\delta<1$, with probability at least $1-\delta$,
\begin{align}
 \lVert\widehat C_P-\alpha_{m,n}M\rVert_\op
 &\le \varepsilon_{n,\delta},
 \label{supp:eq:fixed-concentration}\\
 \varepsilon_{n,\delta}
 &:=cK^2L_sL_t
 \left\{
 \sqrt{\frac{D_\delta}{n-1}}
 +\frac{D_\delta}{n-1}
 \right\},\nonumber\\
 D_\delta&:=d_s+d_t+\log(2/\delta).\nonumber
\end{align}
The same numerical tail bound holds for each permutation chosen before seeing
the data.  This is not a simultaneous high-probability bound on the supremum
over all such permutations.
\end{theorem}

\begin{proof}
Fix unit vectors $a\in\R^{d_s}$ and $b\in\R^{d_t}$.  The scalar
$a^\top(\widehat C_P-\E\widehat C_P)b$ is a centered quadratic form in the
vector obtained by stacking the mutually independent entries of
$Z,W_s,W_t$.  To make the coefficient explicit, put
$u=A_s^\top a$, $v=A_t^\top b$, and $N=n-1$.  Before symmetrization, its four
nonzero Kronecker blocks are, up to transposition,
\[
 \begin{gathered}
 \frac1N(uv^\top)\otimes(P^\top H_n),\qquad
 \frac{\sigma_t}{N}(ub^\top)\otimes(P^\top H_n),\\
 \frac{\sigma_s}{N}(av^\top)\otimes H_n,\qquad
 \frac{\sigma_s\sigma_t}{N}(ab^\top)\otimes H_n.
 \end{gathered}
\]
After symmetrization, the stacked coefficient matrix has operator norm
at most $cL_sL_t/(n-1)$ and Frobenius norm at most
$cL_sL_t/\sqrt{n-1}$ because $\lVert H_n\rVert_\op=1$ and
$\lVert H_n\rVert_\F=\sqrt{n-1}$; multiplication by $P$ changes neither norm.
For $t>0$, the Hanson--Wright inequality gives, with probability at least $1-2e^{-t}$,
\[
 \begin{aligned}
 &|a^\top(\widehat C_P-\E\widehat C_P)b|\\
 &\qquad\le cK^2L_sL_t
 \left[\sqrt{t/(n-1)}+t/(n-1)\right].
 \end{aligned}
\]
Apply this bound to $1/4$-nets of the two unit spheres and use the standard net
comparison between bilinear forms and the operator norm.  The two net
cardinalities contribute only a universal multiple of $d_s+d_t$ to $t$.
\end{proof}

Let $\mathcal U_s$ and $\mathcal U_t$ denote the leading rank-$r$ left and
right singular subspaces of $M$, and let
$\gamma_r=\sigma_r(M)-\sigma_{r+1}(M)>0$.

\begin{corollary}[Achievable quotient-subspace rate]
\label{supp:cor:achievable}
Let $\widehat{\mathcal U}_s,\widehat{\mathcal U}_t$ be the leading rank-$r$
singular subspaces of $\widehat C_P$.  If $\alpha_{m,n}\ne0$ and
$\varepsilon_{n,\delta}\le |\alpha_{m,n}|\gamma_r/2$, then simultaneously
\[
 \max\left\{
 \lVert\sin\Theta(\widehat{\mathcal U}_s,\mathcal U_s)\rVert_\op,
 \lVert\sin\Theta(\widehat{\mathcal U}_t,\mathcal U_t)\rVert_\op
 \right\}
 \le
 \frac{2\varepsilon_{n,\delta}}
 {|\alpha_{m,n}|\gamma_r}.
\]
Thus the square-root regime requires
$(n-1)\alpha_{m,n}^2\gamma_r^2\gtrsim
K^4L_s^2L_t^2D_\delta$ for a fixed target angle.
\end{corollary}

\begin{proof}
The nonzero singular-value gap of $\alpha_{m,n}M$ is
$|\alpha_{m,n}|\gamma_r$.  Apply Wedin's singular-subspace perturbation bound
to \eqref{supp:eq:fixed-concentration}.
\end{proof}

\section{A single-experiment Gaussian minimax closure}

The exact sample cross-covariance in \eqref{supp:eq:model} is a sum of products and
is not an iid-entry Gaussian matrix at finite $n$.  To close an upper and a
lower bound in one explicit statistical experiment, we therefore declare the
following \emph{Gaussian paired-summary surrogate}.  It retains the exact
fixed-count attenuation but replaces the summary fluctuation by isotropic
Gaussian noise:
\begin{equation}
 W=\alpha_{m,n}M+\frac{\sigma}{\sqrt N}G,
 \label{supp:eq:gaussian-summary}
\end{equation}
where $N=n-1$ and $G_{ab}\stackrel{\mathrm{iid}}{\sim}N(0,1)$. This is a model for a route that exposes a whitened centered second-order
summary.  It is not asserted to be the exact finite-sample distribution of
$\widehat C_P$.

For $1\le r\le\tfrac12\min(d_s,d_t)$, let
\[
 \mathcal M_{r,\gamma}=\{\gamma UV^\top:
 U\in\St(d_s,r),\,V\in\St(d_t,r)\},
\]
and write $\mathcal U_s(M)$ and $\mathcal U_t(M)$ for its column and row
Grassmann points.  For estimated subspaces define the normalized joint loss
\begin{equation}
 \ell_G(\widehat M,M)
 =\frac1r\sum_{j\in\{s,t\}}
 \|\sin\Theta(\widehat{\mathcal U}_j,\mathcal U_j(M))\|_\F^2.
 \label{supp:eq:normalized-grassmann-loss}
\end{equation}

\begin{theorem}[Gaussian paired-summary minimax law]
\label{supp:thm:gaussian-summary-minimax}
For the single experiment \eqref{supp:eq:gaussian-summary}, there are universal
constants $0<c<C<\infty$ such that
\begin{equation}
 \begin{aligned}
 & c\left\{1\wedge\frac{\sigma^2(d_s+d_t-2r)}
                    {N\alpha_{m,n}^2\gamma^2}\right\}\\
 &\quad\le \inf_{\widehat M}\sup_{M\in\mathcal M_{r,\gamma}}
                  \E_M\ell_G(\widehat M,M)\\
 &\quad\le C\left\{1\wedge\frac{\sigma^2(d_s+d_t-2r)}
                    {N\alpha_{m,n}^2\gamma^2}\right\}.
 \end{aligned}
 \label{supp:eq:gaussian-summary-minimax}
\end{equation}
The fraction is interpreted as $+\infty$ when $\alpha_{m,n}=0$.  Hence this
summary experiment has a nontrivial joint quotient-recovery threshold
\[
 N\alpha_{m,n}^2\gamma^2
 \asymp \sigma^2(d_s+d_t-2r).
\]
In particular, $m=1$ erases the centered mean exactly, whereas $m=0$ leaves
$N\alpha_{0,n}^2=1/N$ and therefore does not yield consistent recovery at
fixed signal-to-noise ratio.
\end{theorem}

\begin{proof}
For the upper bound, take the rank-$r$ truncated SVD of $W$.  Put
$s=|\alpha_{m,n}|\gamma$ and $E=\sigma G/\sqrt N$.  Wedin's inequality on
$\{\|E\|_\op\le s/2\}$ and the trivial loss bound off that event give
\[
 \ell_G(\widehat M,M)
 \le 8\min\{1,\|E\|_\op^2/s^2\}.
\]
Since $\E\|G\|_\op^2\le C_0(d_s+d_t)$ and
$d_s+d_t-2r\asymp d_s+d_t$ under the stated low-rank condition, Jensen's
inequality proves the upper side.

For the lower side, first fix $V$ and pack a local graph chart of
$\Gr(r,d_s)$.  A standard Grassmann packing contains
$\exp\{c_0r(d_s-r)\}$ elements with normalized squared sine separation
of order $\rho^2$ and aligned-frame squared distance of order $r\rho^2$.
For two resulting Gaussian laws,
\[
 \begin{aligned}
 D_{\rm KL}(\mathbb P_M\|\mathbb P_{M'})
   &=\frac{N\alpha_{m,n}^2}{2\sigma^2}\|M-M'\|_\F^2\\
   &\le C_1\frac{N\alpha_{m,n}^2\gamma^2}{\sigma^2}r\rho^2 .
 \end{aligned}
\]
Choosing
$\rho^2=c_2\{1\wedge\sigma^2(d_s-r)/(N\alpha_{m,n}^2\gamma^2)\}$
and applying Fano gives the left-Grassmann lower bound.  Fixing $U$ and packing
$\Gr(r,d_t)$ gives its right analogue.  The maximum of these two lower bounds
is at least a universal multiple of their dimension-summed, unit-truncated
form, proving \eqref{supp:eq:gaussian-summary-minimax}.  This is the usual Gaussian
matrix-denoising packing argument specialized by the fixed-count attenuation
\cite{cai2018rateoptimal}; the rate itself is not claimed as new.
\end{proof}

\begin{corollary}[Source-conditioned target and functional risk]
\label{supp:cor:source-conditioned-minimax}
Suppose the source frame $U$ is part of the conditioned route context.  Then
$T=W^\top U=\alpha_{m,n}\gamma V+(\sigma/\sqrt N)Z$, with iid standard
Gaussian $Z$, is sufficient for the target Grassmann point and
\begin{equation}
 \inf_{\widehat{\mathcal U}_t}
 \sup_{V\in\St(d_t,r)}
 \frac1r\E
 \|\sin\Theta(\widehat{\mathcal U}_t,[V])\|_\F^2
 \asymp
 1\wedge\frac{\sigma^2(d_t-r)}
 {N\alpha_{m,n}^2\gamma^2}.
 \label{supp:eq:conditioned-target-minimax}
\end{equation}
If $Z_t$ is a fresh isotropic target coordinate and
$J_t:\R^{d_t}\to\mathcal H_t$ is a known isometry, then for
$f_V(Z_t)=J_tP_VZ_t$,
\begin{equation}
 \E_{Z_t}\|f_{\widehat V}(Z_t)-f_V(Z_t)\|^2
 =2\|\sin\Theta(\widehat{\mathcal U}_t,[V])\|_\F^2.
 \label{supp:eq:isotropic-functional-exact}
\end{equation}
Consequently the minimax functional risk is exactly of order
\[
 r\left\{1\wedge\frac{\sigma^2(d_t-r)}
 {N\alpha_{m,n}^2\gamma^2}\right\}.
\]
Covariance bounds and a bi-Lipschitz $J_t$ replace the equality by the
corresponding two-sided constants.
\end{corollary}

\begin{proof}
Gaussian orthogonal projections onto $U$ and $U^\perp$ are independent; the
latter has zero mean for every $V$, so $T$ is sufficient.  The upper and lower
bounds are the one-sided SVD and Grassmann-packing arguments from
Theorem~\ref{supp:thm:gaussian-summary-minimax}.  For the functional identity, use
isotropy and
$\|P_{\widehat V}-P_V\|_\F^2=2\|\sin\Theta(\widehat V,V)\|_\F^2$.
\end{proof}

\section{A hidden-cycle raw-pair phase transition}
\label{app:arxiv-hidden-cycle}

The Gaussian surrogate above gives a complete continuous minimax rate but uses
an idealized noise law.  A stronger all-estimator statement is possible for an
exact centered Gaussian raw-pair model that mirrors a randomized version of the
implemented corruption design: exactly $m$ rows are fixed and the complement
is one cycle.

Let $N=n-1$ and let $R\in\R^{n\times N}$ satisfy
$R^\top R=I_N$ and $RR^\top=H_n$.  Let $\mathcal C_{n,m}$ contain the
permutations with $m$ fixed points and one cycle on the other $n-m$ points
(with the identity as the $m=n$ case), where $n-m=0$ or $n-m\ge2$, and put
$O_P=R^\top PR\in O(N)$.  Conditional on an unobserved
$P\in\mathcal C_{n,m}$, observe centered raw arrays
$\mathsf X\in\R^{N\times d_s}$ and
$\mathsf Y\in\R^{N\times d_t}$ whose vectorization is Gaussian with covariance
\begin{equation}
 \Sigma_{M,P}=
 \begin{pmatrix}
 I_{Nd_s}&O_P\otimes M\\
 O_P^\top\otimes M^\top&I_{Nd_t}
 \end{pmatrix},
 \qquad \|M\|_\op<1.
 \label{supp:eq:hidden-cycle-model}
\end{equation}
The nuisance $P$ is not revealed to the estimator.  This is one exact
finite-sample statistical experiment; unlike
Eq.~\eqref{supp:eq:gaussian-summary}, it exposes all centered Gaussian pairs rather
than only a noisy matrix summary.

\begin{lemma}[Overlap concentration for the fixed-count cycle class]
\label{supp:lem:cycle-overlap}
If $P,Q$ are independent and uniform on $\mathcal C_{n,m}$ and
$T_{P,Q}=\operatorname{tr}(O_P^\top O_Q)$, then
\[
 \E T_{P,Q}=N\alpha_{m,n}^2
\]
and, for every $t\in\R$,
\begin{equation}
 \log\E\exp\{t(T_{P,Q}-N\alpha_{m,n}^2)\}
 \le Cnt^2
 \label{supp:eq:cycle-overlap-mgf}
\end{equation}
for a universal constant $C$.
\end{lemma}

\begin{proof}
Because $RR^\top=H_n$ and permutations commute with $H_n$,
\[
 T_{P,Q}=\operatorname{tr}(P^\top QH_n)
 =\#\{i:P(i)=Q(i)\}-1.
\]
For every $i$, a uniform member of $\mathcal C_{n,m}$ fixes $i$ with
probability $m/n$ and maps it to each $j\ne i$ with probability
$(n-m)/[n(n-1)]$.  Summing the agreement probability over $i$ gives
$\E T_{P,Q}=N\alpha_{m,n}^2$.

For concentration, fix $P$ and write $Q=\Pi C\Pi^{-1}$, where $C$ is one
canonical permutation of cycle type $(1^m,n-m)$ and $\Pi$ is uniform on the
symmetric group.  This induces the uniform law on $\mathcal C_{n,m}$.  If a
transposition $\tau=(a\ b)$ replaces $\Pi$ by $\tau\Pi$, then $Q$ becomes
$\tau Q\tau$ and can differ from $Q$ only on
$\{a,b,Q^{-1}(a),Q^{-1}(b)\}$.  Hence the agreement count changes by at most
four.  Reveal the images of $\Pi$ sequentially.  Two possible values at one
reveal can be coupled by just such a transposition, so every conditional range
in the Doob martingale is at most four.  Hoeffding's martingale lemma yields
\eqref{supp:eq:cycle-overlap-mgf}; averaging the conditional inequality over $P$
does not change the bound.  Related agreement and fixed-point statistics for
products and commutators of random permutations are studied in
\cite{diaconis2014unseparated}.
\end{proof}

Let $\mathbb Q_{M,P}$ denote the conditional law in
Eq.~\eqref{supp:eq:hidden-cycle-model}, let
$\mathbb Q_M=|\mathcal C_{n,m}|^{-1}\sum_P\mathbb Q_{M,P}$, and let
$\mathbb Q_0$ denote the independent law.  The next identity exposes the
extra $N\gamma^4$ term through which full point-cloud information can beat a
pure $N\alpha^2$ law outside the weak-signal regime.
Cycle-factorized Gaussian likelihood moments and weak-correlation expansions
are established in correlated-database and broken-sample theory
\cite{k2022detecting,elimelech2023phase,jiao2026broken}; the contribution
below is their centered fixed-count one-cycle specialization and joint
carrier-subspace consequence.

\begin{lemma}[Exact rank-one mixture second moment]
\label{supp:lem:cycle-chi-square}
Let $A_{P,Q}=O_P^\top O_Q+O_Q^\top O_P$. For $M=\gamma uv^\top$, $\|u\|=\|v\|=1$, and $0<\gamma<1$,
\begin{equation}
 \begin{aligned}
 &1+\chi^2(\mathbb Q_M,\mathbb Q_0)\\
 &\quad=\E_{P,Q}\det\!\left[(1+\gamma^4)I_N-\gamma^2 A_{P,Q}\right]^{-1/2}.
 \end{aligned}
 \label{supp:eq:cycle-chi-square-exact}
\end{equation}
Consequently, for $0<\gamma\le1/2$,
\begin{equation}
 \log\{1+\chi^2(\mathbb Q_M,\mathbb Q_0)\}
 \le N\alpha_{m,n}^2\gamma^2+Cn\gamma^4.
 \label{supp:eq:cycle-chi-square-bound}
\end{equation}
\end{lemma}

\begin{proof}
Feature rotations reduce the likelihood ratio to the scalar coordinates along
$u$ and $v$.  Gaussian integration of the product of the two conditional
likelihood ratios gives Eq.~\eqref{supp:eq:cycle-chi-square-exact}.  If the
eigenvalues of $O_P^\top O_Q$ are $e^{i\theta_k}$, its logarithm is
\[
 \sum_{\ell\ge1}\frac{\gamma^{2\ell}}{\ell}
 \operatorname{Re}\operatorname{tr}\{(O_P^\top O_Q)^\ell\}
 \le \gamma^2T_{P,Q}+CN\gamma^4.
\]
Apply Lemma~\ref{supp:lem:cycle-overlap} with $t=\gamma^2$ and absorb $N\le n$.
\end{proof}

\begin{theorem}[Hidden-cycle quotient-recovery phase transition]
\label{supp:thm:hidden-cycle-phase}
Assume $d_s,d_t\ge2$, $0<\gamma\le1/2$, and let
$M=\gamma uv^\top$.  For an estimator of the projective source and target
carriers define
\[
 \ell_\vee((\widehat u,\widehat v),(u,v))
 =\max\{\sin^2\angle(\widehat u,u),
          \sin^2\angle(\widehat v,v)\}.
\]
There are universal constants $c_0,c_1,C_0>0$ with the following properties.

If
\begin{equation}
 N\alpha_{m,n}^2\gamma^2+n\gamma^4
 \le c_0(d_s+d_t),
 \label{supp:eq:hidden-cycle-lower-condition}
\end{equation}
then every estimator receiving the complete centered raw arrays satisfies
\begin{equation}
 \inf_{\widehat u,\widehat v}
 \sup_{u,v}\sup_{P\in\mathcal C_{n,m}}
 \E_{M,P}\ell_\vee
 \ge c_1.
 \label{supp:eq:hidden-cycle-lower}
\end{equation}
Conversely, for every fixed $P\in\mathcal C_{n,m}$, the leading singular
vectors of $N^{-1}\mathsf X^\top\mathsf Y$ have error at most a chosen
constant $\eta>0$ with high probability whenever
\begin{equation}
 |\alpha_{m,n}|\gamma\ge C_0\eta^{-1}
 \left(\sqrt{D_\delta/N}+D_\delta/N\right),
 \label{supp:eq:hidden-cycle-upper-condition}
\end{equation}
where $D_\delta=d_s+d_t+\log(2/\delta)$. Thus, when $d_s+d_t\lesssim N$ and $n\gamma^4$ is below a sufficiently small
multiple of $d_s+d_t$, the same raw-pair experiment has the matching
constant-accuracy threshold
\begin{equation}
 N\alpha_{m,n}^2\gamma^2\asymp d_s+d_t.
 \label{supp:eq:hidden-cycle-threshold}
\end{equation}
\end{theorem}

\begin{proof}
For the lower bound, take constant-separated projective-sphere packings for
$u$ and $v$ with logarithmic cardinality at least $c(d_s+d_t)$.  The average
KL divergence to the common reference $\mathbb Q_0$ is no larger than the
logarithm of the chi-square second moment in
Eq.~\eqref{supp:eq:cycle-chi-square-bound}.  Fano's inequality yields
Eq.~\eqref{supp:eq:hidden-cycle-lower}; using a uniform prior on $P$ is valid because
Bayes risk lower-bounds the displayed worst-nuisance risk.

For the upper bound,
$\E_{M,P}[N^{-1}\mathsf X^\top\mathsf Y]=\alpha_{m,n}M$ because
$\operatorname{tr}(O_P)=m-1$.  A Gaussian quadratic-form bound followed by
sphere nets controls its operator fluctuation by the right side of
Eq.~\eqref{supp:eq:hidden-cycle-upper-condition} without the factor $\eta^{-1}$.
Wedin's inequality then gives the claimed angle.  Under the final weak-signal
and dimension conditions, the $n\gamma^4$ term in
Eq.~\eqref{supp:eq:hidden-cycle-lower-condition} is smaller than the packing
dimension, so the upper and lower thresholds agree up to universal constants.
\end{proof}

\begin{corollary}[All-estimator functional obstruction]
\label{supp:cor:hidden-cycle-functional}
Let the target projective carrier embed isometrically into a function Hilbert
space and let $\mathcal A_B(\widehat v,v)=B\sin\angle(\widehat v,v)$ be the
worst-case approximation error on its radius-$B$ one-dimensional ball.  A
packing that varies only $v$ in the preceding proof gives
\[
 \begin{aligned}
 &N\alpha_{m,n}^2\gamma^2+n\gamma^4\le c_0d_t\\
 &\qquad\Longrightarrow\quad
 \inf_{\widehat v}\sup_{u,v,P}\E\mathcal A_B(\widehat v,v)^2\ge c_1 B^2.
 \end{aligned}
\]
This lower bound applies to every estimator of the complete centered Gaussian
pairs, not only to a spectral summary.  It does not automatically apply to
uncentered Transformer activations or to non-Gaussian algorithms outside the
declared model.
\end{corollary}

\section{Scope of the Matching Lower Bound}

The preceding theorem concerns the P1 route that exposes the aligned centered
cross-covariance.  A matching lower bound follows under an adversarial
operator-norm envelope.  It is a deterministic modulus-of-continuity result,
not a statistical minimax theorem for the sub-Gaussian experiment above.
Matching noise-to-gap rates and two-point perturbation constructions are
standard in singular-subspace theory~\cite{cai2018rateoptimal}; the result below
records the exact envelope needed by this route.

For $W=\alpha M+E$, let an estimator return either the rank-$r$ left or right
subspace $\widehat{\mathcal U}_j(W)$, $j\in\{s,t\}$.  Let
$\mathcal M_{r,\gamma}$ contain all rank-$r$ matrices with
$\sigma_r(M)=\gamma$, and measure error by the largest principal sine.

\begin{theorem}[Deterministic operator-envelope minimax bound]
\label{supp:thm:summary-minimax}
Fix $j\in\{s,t\}$.  Suppose $d_j\ge r+1$, the opposite dimension is at least
$r$, $\alpha\ne0$, and the observation class is
\[
 \mathcal E_{\alpha,\varepsilon}(M)
 =\{W=\alpha M+E:\lVert E\rVert_\op\le\varepsilon\}.
\]
Write the worst-case subspace risk as
\[
 \begin{aligned}
 R_j={}&\inf_{\widehat{\mathcal U}_j}
 \sup_{\substack{M\in\mathcal M_{r,\gamma}\\
                  W\in\mathcal E_{\alpha,\varepsilon}(M)}}\\[-2pt]
 &\quad\lVert\sin\Theta(\widehat{\mathcal U}_j(W),\mathcal U_j(M))\rVert_\op .
 \end{aligned}
\]
There are universal constants $0<c<C<\infty$ such that
\begin{equation}
 c\min\left\{1,\frac{\varepsilon}{|\alpha|\gamma}\right\}
 \le R_j\le
 C\min\left\{1,\frac{\varepsilon}{|\alpha|\gamma}\right\}.
 \label{supp:eq:summary-minimax}
\end{equation}
Consequently, the $\varepsilon/(|\alpha|\gamma)$ perturbation dependence in
Corollary~\ref{supp:cor:achievable} is envelope-sharp up to constants for either
singular subspace.  This conclusion does not identify the statistical minimax
risk under the distributional assumptions of
Theorem~\ref{supp:thm:fixed-concentration}.
\end{theorem}

\begin{proof}
The upper bound is Wedin's inequality when
$\varepsilon\le|\alpha|\gamma/2$ and the trivial bound one otherwise.

For the left-subspace lower bound, fix orthonormal right vectors
$v_1,\ldots,v_r$ and left vectors $u_1,\ldots,u_{r+1}$.  Let
$U_0=(u_1,\ldots,u_r)$ and let $U_1$ replace $u_1$ by
$u_1\cos\theta+u_{r+1}\sin\theta$.  Set
$M_j=\gamma U_jV^\top$.  The single matrix
$W=\alpha(M_0+M_1)/2$ belongs to both uncertainty sets whenever
$|\alpha|\gamma\sin(\theta/2)\le\varepsilon$.  Because the observation is
identical in the two cases, the angular triangle inequality forces at least
one of the two subspace errors to be at least $\tfrac12\sin\theta$.  For
$0\le\theta\le\pi/2$, this is within a universal factor of
$\sin(\theta/2)$.  Choosing
$\theta$ at the largest admissible constant-truncated value proves the lower
bound.  Interchanging the source and target roles proves the right-subspace
version.
\end{proof}

The restriction to the cross-covariance observation cannot be silently
removed.

\begin{proposition}[A zero-risk raw experiment at $\kappa=0$]
\label{supp:prop:no-global-kappa}
No positive instancewise or model-class-uniform risk lower bound can follow
from $\kappa$ alone without further restrictions.  Indeed, fix any nonzero
$x\in\R^n$ and consider the scalar noiseless parameter class
$a\in[a_-,a_+]\subset(0,\infty)$, $P\in\mathcal P_{n,0}$, with observations
\[
 y=aPx,
 \qquad a>0,
\]
where every $P$ is a strict derangement, so $\kappa=0$.  Under any loss that
vanishes at the true $a$, the minimax risk over this class is zero because
\[
\widehat a=\frac{\lVert y\rVert_2}{\lVert x\rVert_2}=a
\]
for every $(a,P)$.
\end{proposition}

\begin{remark}
The proposition is not a pathology.  Unlabeled and partially shuffled
regression exploit global point-cloud constraints to recover a map or a
permutation.  Hence an $n\kappa^2$ law can be a sharp law for a specified
pairwise statistic or a local weak-correlation experiment, but not a universal
law for every algorithm receiving the full two point clouds.
\end{remark}

\section{Exact weak-signal information in the raw experiment}
\label{app:arxiv-fisher}

Although a global $\kappa$-only lower bound is false, the $n\kappa^2$ factor is
not merely an artifact of Wedin's inequality.  It is the exact local Fisher
information scale at the no-correlation point of a natural latent-permutation
Gaussian experiment.  Scalar broken-sample correlation has classical Fisher
information precedents~\cite{degroot1980broken}; here the parameter is
matrix-valued and the permutation has a fixed number of correct pairs.

Let $\mathcal P_{n,m}$ be the set of permutations with exactly $m$ fixed
points, with a strict derangement on the complement, and draw $P$ uniformly
from this set.  Conditional on $P$, let the stacked vectors
$x\in\R^{nd_s}$ and $y\in\R^{nd_t}$ be jointly Gaussian with covariance
\begin{equation}
 \Sigma_{M,P}=
 \begin{pmatrix}
 I_{nd_s} & P\otimes M\\
 P^\top\otimes M^\top & I_{nd_t}
 \end{pmatrix},
 \qquad \lVert M\rVert_\op<1,
 \label{supp:eq:mixture-model}
\end{equation}
and hide $P$.  Denote the resulting mixture law by $\mathbb P_M$.

\begin{theorem}[Exact Fisher information at the weak-signal point]
\label{supp:thm:fisher}
For a direction $A\in\R^{d_s\times d_t}$, the score of
$\{\mathbb P_M\}$ at $M=0$ is
\[
 \dot\ell_0[A]=x^\top(\overline P\otimes A)y,
 \qquad
 \overline P:=\E P
 =\frac1n\bm1\bm1^\top+\alpha_{m,n}H_n.
\]
For directions $A,B$,
\begin{equation}
 \begin{aligned}
 \E_0[\dot\ell_0[A]\dot\ell_0[B]]
   &=I_{n,m}\langle A,B\rangle_\F,\\
 I_{n,m}&=1+(n-1)\alpha_{m,n}^2 .
 \end{aligned}
 \label{supp:eq:fisher-information}
\end{equation}
Let $R\in\R^{n\times(n-1)}$ satisfy $R^\top R=I_{n-1}$ and
$RR^\top=H_n$.  If the observed row matrices are replaced by the centered
coordinates $(R^\top X,R^\top Y)$, the information is exactly
$(n-1)\alpha_{m,n}^2$.
\end{theorem}

\begin{proof}
At $M=0$, all mixture components coincide with independent standard Gaussian
$x$ and $y$.  Differentiating a component density in direction $A$ gives
$x^\top(P\otimes A)y$; differentiating the mixture therefore replaces $P$ by
$\overline P$.  Exchangeability gives diagonal entries $m/n=\kappa$ and
off-diagonal entries $(1-\kappa)/(n-1)$ in $\overline P$, which is equivalent
to the displayed decomposition.  Independence and Gaussian isotropy yield
\[
 \E_0[(x^\top Cy)(x^\top Dy)]=\langle C,D\rangle_\F.
\]
Thus the information multiplier is
$\lVert\overline P\rVert_\F^2$.  Its eigenvalue on
$\operatorname{span}\{\bm1\}$ is one and its eigenvalue on
$\bm1^\perp$ is $\alpha_{m,n}$, proving
$\lVert\overline P\rVert_\F^2=1+(n-1)\alpha_{m,n}^2$.  Double centering removes
the first eigenspace.
\end{proof}

\begin{corollary}[Local information lower bound]
\label{supp:cor:cramer-rao}
Assume the usual differentiability and finite-second-moment regularity
conditions.  Every estimator of the $d_sd_t$ free entries of $M$ that is
locally unbiased at $M=0$ satisfies
\[
 \E_0\lVert\widehat M\rVert_\F^2
 \ge \frac{d_sd_t}{I_{n,m}},
\]
and, when $\alpha_{m,n}\ne0$, the centered experiment replaces $I_{n,m}$ by
$(n-1)\alpha_{m,n}^2$.  If $\alpha_{m,n}=0$, the centered score is zero and no
regular estimator with identity local derivative exists.  Thus, in the regular
weak-correlation regime with
$n\alpha_{m,n}^2\to\infty$, the raw experiment itself has local effective
sample size $n\alpha_{m,n}^2$.
\end{corollary}

In the standardized centered hidden-uniform-permutation experiment this local
bound is attained at $M=0$.  Writing $X,Y$ for the observed row matrices and
$N=n-1$, define
\[
 \widetilde M=\frac{1}{N\alpha_{m,n}}X^\top H_nY,
 \qquad \alpha_{m,n}\ne0.
\]
At $M=0$,
\begin{equation}
 \operatorname{Cov}_0(\operatorname{vec}\widetilde M)
 =\frac{1}{N\alpha_{m,n}^2}I_{d_sd_t},
 \label{supp:eq:efficient-local-estimator}
\end{equation}
so the centered cross-covariance estimator exactly reaches the local
Cram\'er--Rao matrix bound.  This is local efficiency for correlation-matrix
estimation; it is not a global subspace minimax statement because a subspace is
undefined at $M=0$.

\begin{remark}[Why this is not advertised as a global minimax theorem]
Equation~\eqref{supp:eq:fisher-information} is exact, but it is local at $M=0$.
At higher signal, the hidden permutation becomes estimable and global
rematching can reveal information not contained in the pairwise
cross-covariance.  A nonasymptotic minimax theorem for the entire raw experiment
must therefore include signal strength and a rematching regime; it cannot
depend on $\kappa$ alone.  Proposition~\ref{supp:prop:no-global-kappa} proves that
this qualification is logically necessary.
\end{remark}

\section{Quotient identifiability}

The cross-architecture carrier should be an equivalence class rather than a
chosen low-rank frame.  The quotient below is standard fixed-rank matrix
geometry~\cite{absil2015lowrank}; its role here is to specify the estimand,
not to claim a new quotient construction.  Define
\[
 \Theta_r=\St(d_s,r)\times\mathrm{GL}(r)\times\St(d_t,r)
\]
and write $\theta=(U_s,K,U_t)$.  The group
$G=O(r)\times O(r)$ has the following right action:
\begin{equation}
 (U_s,K,U_t)\cdot(Q_s,Q_t)
 =\bigl(U_sQ_s,Q_s^\top KQ_t,U_tQ_t\bigr).
 \label{supp:eq:gauge-action}
\end{equation}

\begin{proposition}[Fixed-rank factorization quotient]
\label{supp:thm:quotient}
Let $\Phi:\Theta_r\to\R^{d_s\times d_t}$ be
$\Phi(U_s,K,U_t)=U_sKU_t^\top$.  Then the fibers of $\Phi$ are exactly the
$G$-orbits.  Consequently,
\[
 \Theta_r/G\ \cong\ \{M\in\R^{d_s\times d_t}:\operatorname{rank}M=r\}.
\]
For every statistical route whose law depends on $\theta$ only through $M$,
no representative $(U_s,K,U_t)$ is distinguishable beyond this quotient.  If
the map $M\mapsto\mathbb P_M$ is injective, then $M$ and the source and target
Grassmann points $[U_s]\in\Gr(r,d_s)$ and $[U_t]\in\Gr(r,d_t)$ are
identifiable, whereas the internal frames are not.
\end{proposition}

\begin{proof}
The action in \eqref{supp:eq:gauge-action} leaves $U_sKU_t^\top$ unchanged.  Conversely,
suppose $U_sKU_t^\top=\widetilde U_s\widetilde K\widetilde U_t^\top$ with
$K,\widetilde K$ invertible.  The two matrices have the same column and row
spaces, so orthonormality gives
$\widetilde U_s=U_sQ_s$ and $\widetilde U_t=U_tQ_t$ for orthogonal
$Q_s,Q_t$.  Substitution yields
$\widetilde K=Q_s^\top KQ_t$.  Hence the two triples lie in the same orbit.
\end{proof}

\begin{proposition}[Representative risk is bounded away from zero]
\label{supp:prop:orbit-risk}
Suppose $\theta$ and $\theta\cdot g$ induce the same observation law and let $d$ be a
metric on representatives that is not constant on the orbit.  Then
\[
 \inf_{\widehat\theta}
 \sup_{\eta\in G\theta}
 \E_\eta d(\widehat\theta,\eta)^2
 \ge \frac14\operatorname{diam}_d(G\theta)^2.
\]
Thus a vanishing risk is possible only for a quotient-invariant loss or after a
separate gauge-fixing convention is observed.
\end{proposition}

\begin{proof}
Choose two orbit elements with distance arbitrarily close to the orbit
diameter.  Their data distributions coincide.  Pointwise, the triangle
inequality and $(a+b)^2\le2(a^2+b^2)$ show that the two squared errors cannot
both have expectation below one quarter of their squared distance.
\end{proof}

If a P0 observation is invariant under independent ambient left and right
orthogonal changes, the remaining quotient is coarser still: at most the
singular values of $M$ survive.  In the second-order model below, paired P1
observations with $\alpha\ne0$ expose a coordinate-level cross-covariance and
break this independent-frame ambiguity down to the factor gauge in
Theorem~\ref{supp:thm:quotient}.

\begin{proposition}[Second-order symmetry breaking by correspondence]
\label{supp:prop:second-order-quotient}
Let $A=(A_s^\top,A_t^\top)^\top$ have full column rank and suppose the latent
covariance is the identity.  If the second-order route reveals the two marginal
Grams and a nonzero attenuated cross block,
\[
 A_sA_s^\top,
 \qquad A_tA_t^\top,
 \qquad \alpha A_sA_t^\top,
 \qquad \alpha\ne0,
\]
then it reveals the full block Gram $AA^\top$ and identifies $A$ exactly up to
one common right action $A\mapsto AQ$, $Q\in O(q)$.  If $\alpha=0$, the same
second-order route is invariant to independent actions
$A_s\mapsto A_sQ_s$ and $A_t\mapsto A_tQ_t$; the relative source--target frame
is therefore not identifiable from second moments.
\end{proposition}

\begin{proof}
For full-column-rank matrices, $AA^\top=\widetilde A\widetilde A^\top$ holds
if and only if $\widetilde A=AQ$ for some $Q\in O(q)$.  When $\alpha\ne0$, the
three observed blocks reconstruct $AA^\top$.  When $\alpha=0$, the cross block
is absent and each marginal Gram is unchanged by its own right-orthogonal
action, leaving their relative action unrestricted.
\end{proof}

\section{Exact conversion to functional risk}

Let $\mathcal V_t\subset\R^{d_t}$ be the right singular subspace in
Corollary~\ref{supp:cor:achievable}, with estimate $\widehat{\mathcal V}_t$.  To
connect this coordinate object to functions, declare a known isometric linear
embedding $J_t:\R^{d_t}\to\mathcal H_t$ into a target function Hilbert space.
Set $\mathcal U_t=J_t\mathcal V_t$ and
$\widehat{\mathcal U}_t=J_t\widehat{\mathcal V}_t$, and denote their orthogonal
projectors by $P_t$ and $\widehat P_t$.  This bridge is an assumption; without
an injective, quantitatively controlled map from coordinates to functions, a
coordinate subspace bound has no automatic functional interpretation.

\begin{theorem}[Subspace error equals worst-case functional approximation]
\label{supp:thm:functional-risk}
For every radius $B>0$,
\begin{equation}
 \begin{aligned}
 &\sup_{b\in\mathcal U_t,\ \lVert b\rVert\le B}
   \inf_{\widehat b\in\widehat{\mathcal U}_t}\lVert b-\widehat b\rVert\\
 &\quad=B\lVert(I-\widehat P_t)P_t\rVert_\op\\
 &\quad=B\lVert\sin\Theta(\widehat{\mathcal U}_t,\mathcal U_t)\rVert_\op .
 \end{aligned}
 \label{supp:eq:functional-identity}
\end{equation}
If $Y=b+\xi$, where $\xi$ is a fresh noise element independent of the data used
to construct $\widehat P_t$, $\E\xi=0$, and $\E\lVert\xi\rVert^2<\infty$, then,
conditional on $\widehat P_t$, the oracle projection $\widehat P_tb$ satisfies
the exact excess-risk identity
\begin{align}
 &\sup_{b\in\mathcal U_t,\ \lVert b\rVert\le B}
 \left\{
 \E\lVert Y-\widehat P_tb\rVert^2
 -\E\lVert Y-b\rVert^2
 \right\}
 \nonumber\\
 &\hspace{35mm}=
 B^2\lVert\sin\Theta(\widehat{\mathcal U}_t,\mathcal U_t)\rVert_\op^2.
 \label{supp:eq:functional-square}
\end{align}
\end{theorem}

\begin{proof}
For fixed $b$, the best approximation in
$\widehat{\mathcal U}_t$ is $\widehat P_tb$, with residual
$(I-\widehat P_t)b$.  Taking the supremum over the radius-$B$ ball in
$\mathcal U_t$ gives
$B\lVert(I-\widehat P_t)P_t\rVert_\op$, which is the largest principal sine.
For squared loss, expand both risks; the zero-mean noise cross term cancels.
The second display is a representation-approximation risk: it uses the oracle
carrier $b$ and is not an estimator of $b$ from $Y$.
\end{proof}

\begin{corollary}[Behavioral risk under a declared decoder geometry]
\label{supp:cor:behavior}
Let $\Psi:\mathcal H_t\to(\mathcal Y_t,d_t)$ satisfy, on
$\mathcal U_t+\widehat{\mathcal U}_t$,
\[
 \mu\lVert f-g\rVert
 \le d_t(\Psi(f),\Psi(g))
 \le L\lVert f-g\rVert
\]
for declared constants $0\le\mu\le L$.  Then the worst-case target behavior
error of the projection decoder lies between
\[
 \mu B\lVert\sin\Theta\rVert_\op
 \quad\text{and}\quad
 LB\lVert\sin\Theta\rVert_\op.
\]
Because $J_t$ is isometric, the coordinate and functional principal angles are
equal.  Combining the upper side with Corollary~\ref{supp:cor:achievable} gives a
high-probability functional error of order
\[
 \frac{LBK^2L_sL_t}{|\alpha_{m,n}|\gamma_r}
 \sqrt{\frac{d_s+d_t+\log(2/\delta)}{n-1}}
\]
in the square-root regime.  Theorem~\ref{supp:thm:summary-minimax} and
\eqref{supp:eq:functional-identity} show that this dependence is sharp up to
constants under the declared adversarial operator-norm envelope and isometric
functional bridge.  This is not a statistical lower bound for every estimator
of the raw point clouds.
\end{corollary}

For a distributional Jacobian version, let a fresh target coordinate
$Z_t\in\R^{d_t}$ have covariance $\Gamma_t$, let $P_{\mathcal V}$ and
$P_{\widehat{\mathcal V}}$ be the coordinate projectors, and let
$G_t:\R^{d_t}\to\mathcal H_t$ be a declared linearized decoder.  Define
$f(Z_t)=G_tP_{\mathcal V}Z_t$ and
$\widehat f(Z_t)=G_tP_{\widehat{\mathcal V}}Z_t$.  Then
\begin{align}
 \mathcal E_{\rm func}
 &:=\E\lVert\widehat f(Z_t)-f(Z_t)\rVert^2\nonumber\\
 &=\lVert G_t(P_{\widehat{\mathcal V}}-P_{\mathcal V})
 \Gamma_t^{1/2}\rVert_\F^2\nonumber\\
 &\le
 2r\lVert G_t\rVert_\op^2\lVert\Gamma_t\rVert_\op
 \lVert\sin\Theta(\widehat{\mathcal V}_t,\mathcal V_t)\rVert_\op^2.
 \label{supp:eq:jacobian-functional-risk}
\end{align}
A reverse inequality requires explicit coercivity: for example,
$G_t^*G_t\succeq\mu^2I$ and $\Gamma_t\succeq\lambda_-I$ on
$\mathcal V_t+\widehat{\mathcal V}_t$.  Without such conditions, functional
null directions can hide an arbitrarily large subspace angle.

\section{Scope of the Recovery Results}

Five scoped results have been completed.  First, a fixed, data-independent
pairing design admits exact attenuation, sub-Gaussian concentration, and a
spectral recovery upper bound.  Second, the explicitly declared Gaussian
paired-summary surrogate has matching nonasymptotic statistical upper and lower
bounds in one experiment, including a source-conditioned target-functional
corollary.  This second result is a fixed-count route specialization of
classical Gaussian singular-subspace minimaxity, not a new denoising rate.
Third, the hidden one-cycle centered Gaussian raw-pair experiment has an
all-estimator nonasymptotic lower bound and a matching fixed-accuracy spectral
upper threshold in the declared weak-signal regime.  Fourth, the same
$\varepsilon/(|\alpha|\gamma)$ dependence has a matching deterministic lower
bound under an adversarial operator-norm envelope.  Fifth, under a declared
isometric coordinate-to-function bridge, target
quotient-subspace error equals worst-case functional approximation error.  The
standard quotient proposition specifies the invariant estimand: source and
target Grassmann subspaces, not arbitrary singular-vector representatives.
Both the Gaussian surrogate rate and the hidden-cycle phase theorem close
upper and lower bounds within their declared single experiments.  The latter is
rank-one, centered, hidden-design, and fixed-accuracy rather than an all-SNR
continuous minimax curve.

What cannot be asserted from the fixed-pair fraction alone is a positive
instancewise or model-class-uniform lower bound for every algorithm that sees
both complete point clouds.  Proposition~\ref{supp:prop:no-global-kappa} supplies a
zero-risk class at $\kappa=0$.  The exact Fisher information theorem
recovers $n\alpha_{m,n}^2$ as the correct weak-signal local information scale,
while leaving a mathematically distinct high-signal rematching regime.  A
continuous all-SNR minimax angle law for the hidden-cycle experiment, a theorem
for the single deterministic nested design realization, or an
asymptotic-equivalence theorem connecting the non-Gaussian sample summary to
Eq.~\eqref{supp:eq:gaussian-summary} remains outside the completed claims.

\section{Controls and Uncertainty}
\label{supp:sec:matched-interventions}

In the direct comparisons in Algorithm~\ref{alg:attribution-audit} and Table~\ref{tab:audit-routes}, the correct and wrong sources share the model family, adapted modules, and rank or task-vector structure. Each donor is trained on its own task. Within a pair we fix the recipient, target data, optimizer, schedule, and evaluator. We check donor performance on its own task, verify that the source objects are distinct and load correctly, and inspect prediction diversity, parse rates, and class coverage.

HeteroFusion and Dynamic-F pair runs by training seed. LoRASuite and TransFusion resample the same test items across arms with the trained models fixed. The original Trans-LoRA experiment used a single student seed. Section~\ref{app:arxiv-routes} reports the repeat over three student seeds.

\section{Experimental Comparisons by Route}
\label{supp:sec:empirical-manifestations}

\paragraph{HeteroFusion.}
In Table~\ref{tab:task-specific-matrix}, Near pairs NYT with CoNLL04 and FindVehicle with FabNER. Far crosses the relation-extraction and entity-typing tasks. Section~\ref{supp:app:wrongsource} lists the donor checkpoints. Figure~\ref{fig:offtarget-attribution} uses the same NYT-trained arms on all eleven evaluation tasks. Section~\ref{supp:app:paired} reports their seed-level statistics.

\paragraph{Parameter and initialization controls.}
For the LoRASuite rows of Table~\ref{tab:frozen-endpoints}, the default and transformed initializations use the same 100 target examples and 21 optimizer steps. For TransFusion, the correct DTD and wrong EuroSAT vectors use the same target backbone, released permutation, and scale $\alpha=1$. Section~\ref{supp:app:functional} gives the test-set and resampling details. Table~\ref{tab:static-route-ladder} gives the functional scores of the static probes. Section~\ref{supp:app:nulls} derives their geometric null.

\paragraph{Activation and teacher controls.}
The Dynamic-F interventions underlying Table~\ref{tab:dynamic-correspondence} fix the 300 unlabeled inputs, rank-eight LoRA, and 200 training steps. Section~\ref{supp:app:dynamic-extensions} gives each seed's score under the activation controls. For Trans-LoRA, the no-adapter, wrong-task, and correct-task teachers generate targets for the same input IDs. Section~\ref{app:arxiv-routes} reports the effect of replacing the teacher over three student seeds.

\section{Additional Replay and Pairing Measurements}

Table~\ref{supp:tab:budget-complete} gives the absolute donor-arm scores underlying the contrasts in Figure~\ref{fig:route-interventions}(a,b). The positive-budget runs used nested subsets and a fixed update count within each arm. Across the two endpoint budgets, the paired 95\% interval for the constructor's gain was [68.44, 73.33] F1.

\begin{table}[t]
\centering\small
\caption{Absolute NYT micro-F1 for the Qwen$\to$Llama replay sweep, averaged over three paired seeds.}
\label{supp:tab:budget-complete}
\begin{tabular}{@{}rrrr@{}}
\toprule
Target examples & Correct & Wrong & No source\\
\midrule
0   & 0.77 & 0.77 & 0.77\\
10  & 41.35 & 43.38 & 43.68\\
30  & 52.72 & 53.66 & 55.51\\
100 & 67.05 & 67.16 & 66.51\\
300 & 73.32 & 73.29 & 72.70\\
\bottomrule
\end{tabular}
\end{table}

In the Dynamic-F sweep in Figure~\ref{fig:route-interventions}(c,d), the activation multiset is fixed and all unpaired rows are deranged. The paired 95\% interval for the intact-minus-deranged F1 difference was [8.01, 25.01]. Section~\ref{supp:app:correspondence-diagnostics} reports the corresponding held-out representation diagnostics.

\section{Dynamic-F Full Intervention and Registered Extensions}
\label{supp:app:dynamic-extensions}

Table~\ref{supp:tab:dynamic-full-seeds} reports the full original five-arm intervention and every arm of the two registered extensions. All cells use 300 unlabeled inputs, 200 target-LoRA optimization steps, rank 8, the same setting-specific evaluator, and paired seeds. No arm uses target gold labels for training.

\begin{table}[t]
\centering\small
\setlength{\tabcolsep}{3pt}
\caption{Dynamic-F micro-F1 for each training seed. Table~\ref{tab:dynamic-correspondence} reports the paired summary comparisons.}
\label{supp:tab:dynamic-full-seeds}
\begin{tabular}{@{}lrrr@{}}
\toprule
Activation target & Seed 0 & Seed 1 & Seed 2\\
\midrule
\multicolumn{4}{@{}l}{\emph{Qwen$\rightarrow$Llama, CoNLL04}}\\
correct paired & 20.22 & 19.83 & 20.68\\
task-mismatched & 1.06 & 1.07 & 1.24\\
sample shuffled & 11.89 & 7.59 & 5.78\\
token shuffled & 2.40 & 0.54 & 2.38\\
no source & 1.54 & 1.52 & 1.34\\
\midrule
\multicolumn{4}{@{}l}{\emph{Qwen$\rightarrow$Llama, FabNER}}\\
correct paired & 0.02 & 0.09 & 0.26\\
sample shuffled & 0.00 & 0.00 & 0.00\\
task-mismatched & 17.59 & 21.50 & 18.33\\
no source & 21.28 & 21.65 & 20.89\\
\midrule
\multicolumn{4}{@{}l}{\emph{Llama$\rightarrow$Qwen, CoNLL04}}\\
correct paired & 13.96 & 14.68 & 14.09\\
sample shuffled & 13.67 & 13.41 & 13.59\\
task-mismatched & 13.53 & 14.30 & 14.17\\
no source & 6.55 & 7.18 & 7.30\\
\bottomrule
\end{tabular}
\end{table}

For the original CoNLL04 setting, the correct-minus-sample-shuffled contrasts are +8.33, +12.24, and +14.90 F1, with mean +11.82 and 95\% CI [3.61, 20.03]. For FabNER, the pre-specified correct-minus-strongest-control trajectory is $-21.26$, $-21.56$, and $-20.63$ F1, with mean $-21.15$ and 95\% CI [$-22.33$, $-19.97$]. For reverse-direction CoNLL04, the registered strongest-control trajectory is +0.29, +0.38, and $-0.08$ F1, with mean +0.20 and 95\% CI [$-0.41$, 0.80]. The ADE wrong donor that determines the strongest control in seeds 1--2 also appears among the neutral tasks used to fit the shared map, creating a calibration-domain asymmetry. Against the unaffected sample-shuffled control, all three reverse differences are positive (+0.29, +1.27, +0.50), but the mean +0.69 interval [$-0.60$, 1.97] still crosses zero. We therefore treat FabNER as a negative extension and reverse CoNLL04 as inconclusive, not as evidence that reverse-direction correspondence fails.

\section{Carrier Diagnostics and the NYT Decomposition}
\label{supp:app:carrier-figures}
\begin{figure}[!t]
\centering
\includegraphics[viewport=0 1 344 204,clip,width=\columnwidth]{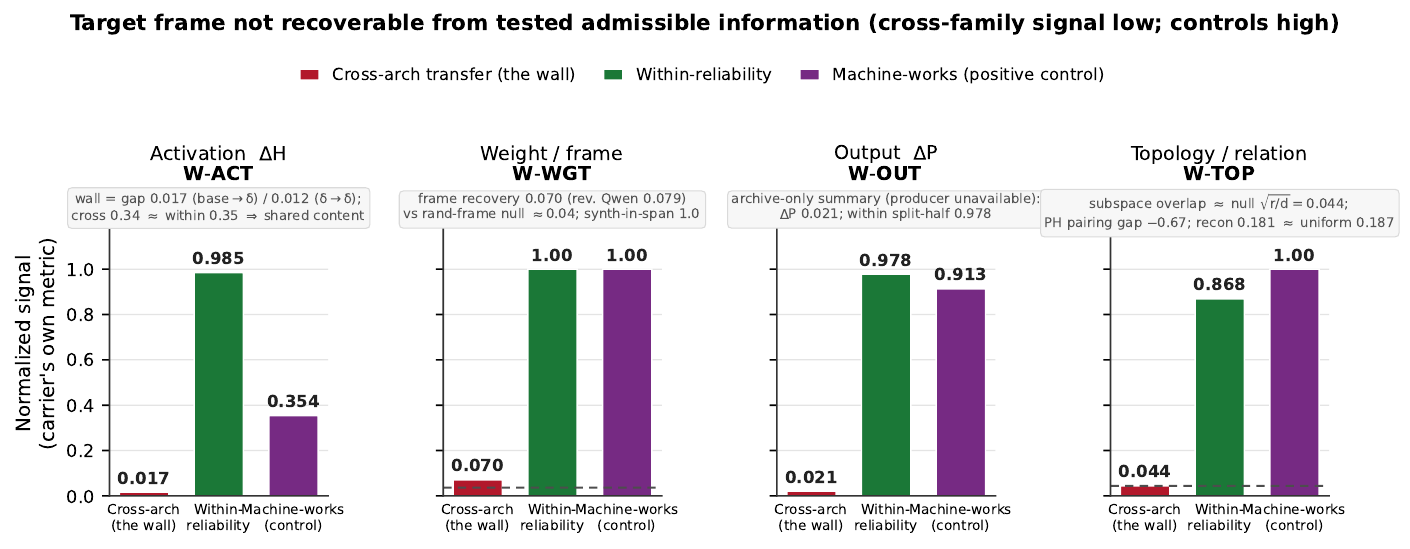}\par\smallskip
\includegraphics[viewport=344 1 676.7 204,clip,width=0.967\columnwidth]{appendix_figures/fig2_carrier_wall.pdf}
\caption{Target-frame recovery under four diagnostics. Within each panel, the bars show cross-architecture transfer (red), within-architecture reliability (green), and the positive control (purple), on the carrier's own normalized scale. Cross-architecture signal was low under all four probes.}
\label{supp:fig:carrier}
\end{figure}

Figure~\ref{supp:fig:carrier} compares activation, weight, output, and subspace diagnostics with their within-architecture or synthetic controls. Figure~\ref{fig:static-robustness} in the main text gives the rank, direction, source-count, and map-fitting sweeps.

\subsection{Historical NYT decomposition}
\label{supp:app:decomp-legacy}
Table~\ref{supp:tab:decomp} reports the earlier NYT-only experiment, including the reverse and third-family constructor runs. Table~\ref{tab:task-specific-matrix} in the main text reports the separate task-matched matrix.

\begin{table}[t]
\centering\small
\setlength{\tabcolsep}{2.2pt}
\caption{Historical NYT decomposition in F1 points. Columns give Qwen to Llama, Llama to Qwen, and Qwen to Mistral. Subscripts give SEs.}
\label{supp:tab:decomp}
\begin{tabular}{@{}lrrr@{}}
\toprule
Arm or contrast & $Q{\to}L$ & $L{\to}Q$ & $Q{\to}M$\\
\midrule
Base, no adapter & 1.07 & 4.15 & 0.69\\
Target-only & $60.81_{\pm0.41}$ & $52.20_{\pm0.39}$ & $57.11_{\pm1.56}$\\
Target constructor & $72.15_{\pm0.23}$ & $67.62_{\pm0.65}$ & $71.18_{\pm0.30}$\\
Correct-source fusion & $74.13_{\pm0.24}$ & $70.18_{\pm0.20}$ & $73.08_{\pm0.34}$\\
Donor on own task & 90.32 & 84.09 & 90.32\\
\midrule
\multicolumn{4}{@{}l}{\emph{Paired differences in F1}}\\
Wrong minus no source & $+0.78_{\pm0.33}$ & -- & $+0.18_{\pm0.52}$\\
Representation matching & $+0.38_{\pm0.28}$ & -- & --\\
Reader initialization & $+1.03_{\pm0.49}$ & -- & --\\
\bottomrule
\end{tabular}
\end{table}

In this experiment the constructor used 111 optimizer updates. Target-only used 152 updates and trained the frozen-reader LoRA writer, with about 70 times fewer trainable parameters. The two Mistral arms used five paired seeds. The reverse wrong-minus-no-source comparison had only one seed and is omitted. Table~\ref{supp:tab:paired-stats} gives the matched-source and constructor contrasts.

\paragraph{Published settings.}
Cross-LoRA reported a 2.27 percentage-point gain on ARC-C for Qwen-1.5B to Llama-3B. Our evaluator check passed, but the released artifact did not specify a unique transport across these widths~\citep{xia2025cross}. In the CD-CKA classification experiment, direct and affine-aligned transfer scored 51.3\% and 99.9\%, respectively~\citep{gao2026contrastive}.

\section{Split-First Representation Diagnostics}
\label{supp:app:correspondence-diagnostics}

For five deterministic train/test splits and three corruption repeats, matched rows and strict derangements were selected independently inside the 225-row train and 75-row test partitions. All 75 leakage records show zero train/test donor-ID overlap and zero unmatched fixed points in either partition. Table~\ref{supp:tab:split-first-diagnostics} reports the aggregate diagnostics.

\begin{table}[t]
\centering\small
\setlength{\tabcolsep}{3pt}
\caption{Pre-training diagnostics for each paired-input fraction. Leading SV and gap refer to the cross-covariance matrix. NRMSE and row cosine are measured on held-out data. The alignment SNR is plotted in Figure~\ref{fig:route-interventions}(d).}
\label{supp:tab:split-first-diagnostics}
\begin{tabular}{@{}rrrrr@{}}
\toprule
$\kappa$ & \shortstack{Leading\\SV} & \shortstack{Spectral\\gap} & \shortstack{Held-out\\NRMSE} & \shortstack{Held-out\\row cosine}\\
\midrule
0.00 & 32.951 & 10.040 & 1.162 & 0.023\\
0.25 & 53.527 & 16.407 & 1.144 & 0.058\\
0.50 & 90.657 & 28.118 & 1.070 & 0.232\\
0.75 & 131.965 & 39.821 & 0.939 & 0.453\\
1.00 & 168.617 & 45.936 & 0.697 & 0.718\\
\bottomrule
\end{tabular}
\end{table}

All aggregate means are monotone. The endpoint-anchored descriptive comparison has $R^2=0.977$ for the top singular value and $R^2=0.997$ for held-out row cosine; these two-parameter summaries are not parameter-free theory tests. The NRMSE ordering is unchanged over relative ridge regularization $10^{-3},10^{-2},10^{-1}$. Across randomized designs, 12/12 spectral replicates, 9/15 alignment-SNR replicates, 11/15 NRMSE replicates, and 12/15 row-cosine replicates are monotone across all five levels. Thus the claim concerns aggregate representation recovery, not universal replicate-wise monotonicity or downstream mediation.

\section{Orbit Ambiguity and Matched Nulls}
\label{supp:app:nulls}

\textbf{Proposition S2 (orbit-label ambiguity).}
Conditional on $O$, suppose the latent frame is uniform over the distinct elements of a signed-permutation orbit $\mathcal G\!\cdot\!x$, while the orbit label is unobserved. Every $O$-measurable estimator identifies the exact orbit element with probability at most $1/|\mathcal G\!\cdot\!x|$. Indeed, the estimator has the same conditional output under each label, so it can be correct for at most one of the equally likely distinct elements. Randomizing an estimator over the group action preserves observable information and equalizes orbit-averaged risk under an invariant loss. This is a conditional ambiguity of the observation model, not a claim that the group action preserves the function of a trained Transformer.

All expectations use $\mathbb{E}[UU^\top]=(r/d)I_d$ for a Haar-uniform $d\times r$ orthonormal frame $U$.

\textbf{Frame-recovery energy into a fixed span.} Let $S$ be a fixed $m$-dimensional admissible source span with projector $P_S$ and let $U_T\in\mathbb{R}^{d\times r}$ be a Haar target frame. Then
\[
\mathbb{E}\left[\frac{\|P_S U_T\|_F^2}{\|U_T\|_F^2}\right]
=\frac{1}{r}\operatorname{tr}\left(P_S\cdot\frac{r}{d}I_d\right)=\frac{m}{d}.
\]
This is a projection-energy null, not an increment-cosine null.

\textbf{Two random frame overlap.} For two independent Haar $r$-frames $U,V\subset\mathbb{R}^d$, conditioning on $U$ gives
\[
\mathbb{E}[\operatorname{tr}(P_U P_V)]
=\operatorname{tr}\left(P_U\cdot\frac{r}{d}I_d\right)=\frac{r^2}{d}.
\]
The mean squared principal cosine is therefore $r/d$, giving an RMS principal-cosine scale $\sqrt{r/d}$; no finite-dimensional concentration claim is needed.

\textbf{Increment Frobenius-cosine floor.} Let $\Delta W_\star=\sum_j\sigma_j p_jq_j^\top$ be the target increment and $\Delta W_t=\sum_i s_i u_iv_i^\top$ a frame-blind transported increment whose frames are Haar and independent. With $X_{ij}=u_i^\top p_j$ and $Y_{ij}=v_i^\top q_j$, cross terms vanish and
\[
\mathbb{E}\!\left[\cos_F^2(\Delta W_t,\Delta W_\star)\right]
=\frac{\sum_{ij}s_i^2\sigma_j^2\,\mathbb{E}X_{ij}^2\,\mathbb{E}Y_{ij}^2}
{\left(\sum_i s_i^2\right)\left(\sum_j\sigma_j^2\right)}
=\frac{1}{d_{\mathrm{out}}d_{\mathrm{in}}}.
\]
The rank cancels, giving the rank-independent RMS floor used by the six-pair transport, rank ablation, and GSM8K probes.

\textbf{Proposition S3 (singular values characterize the two-sided orthogonal orbit).}
For real matrices $A,B\in\mathbb{R}^{m\times n}$, there exist orthogonal $P,Q$ such that $B=PAQ^\top$ if and only if $A$ and $B$ have the same singular-value multiset, including zero multiplicities. Consequently, every statistic invariant to independent left and right orthogonal basis changes factors through the singular values and cannot specify either frame.

\emph{Proof.}
If $B=PAQ^\top$, then $B^\top B=QA^\top AQ^\top$, so the singular values agree. Conversely, write full SVDs $A=U\Sigma V^\top$ and $B=\widetilde U\Sigma\widetilde V^\top$ and take $P=\widetilde UU^\top$ and $Q=\widetilde VV^\top$. This algebraic orbit characterization does not assert that an arbitrary two-sided orthogonal change preserves Transformer function.

\section{Donor Validity and Exact Source Mapping}
\label{supp:app:wrongsource}

The source-content intervention changes donor task identity while holding source family and target-side fusion fixed. The 108-cell claim-bearing matrix contains 60 donor-bearing cells, which reuse eight distinct checkpoints across 20 direction/task/role mappings. Every checkpoint is rank 8 and functional on its intended own-task evaluator; a repeated donor is evaluated once and linked to every use. Tables~\ref{supp:tab:donor-validity} and~\ref{supp:tab:donor-mapping} report donor validity and the exact task mapping.

\begin{table}[t]
\centering\small
\setlength{\tabcolsep}{2pt}
\caption{Own-task micro-F1 of each rank-eight donor using greedy InstructUIE evaluation. All donors trained for three epochs. All Llama donors and Qwen-CoNLL04 used batch size 8 with two accumulation steps. The other Qwen donors used batch size 4 with four steps.}
\label{supp:tab:donor-validity}
\begin{tabular}{@{}p{0.67\columnwidth}rr@{}}
\toprule
Checkpoint & Examples & F1\\
\midrule
\path{llama_RE_conll04_5000} & 5,000 & 71.19\\
\path{llama_ET_FabNER_typing_geo} & 5,000 & 93.18\\
\path{llama_ET_FindVehicle_geo} & 5,000 & 97.25\\
\path{llama_RE_NYT_geo} & 5,000 & 84.09\\
\path{qwen_RE_conll04_5000_LFnative} & 5,000 & 68.88\\
\path{qwen_ET_FabNER_typing_LFnative} & 9,435 & 94.87\\
\path{qwen_ET_FindVehicle_LFnative} & 21,565 & 99.41\\
\path{qwen_RE_New-York-Times-RE_LFnative} & 30,000 & 90.32\\
\bottomrule
\end{tabular}
\end{table}

\begin{table}[t]
\centering\small
\setlength{\tabcolsep}{2.8pt}
\caption{Source tasks for the 60 donor-bearing runs. Each entry uses the checkpoint for that task in the source family and the three fusion seeds 0, 1, and 2. Dashes denote untested arms.}
\label{supp:tab:donor-mapping}
\begin{tabular}{@{}llll@{}}
\toprule
Target task & Correct & Near & Far\\
\midrule
\multicolumn{4}{@{}l}{\emph{Qwen$\to$Llama}}\\
NYT & NYT & CoNLL04 & FindVehicle\\
CoNLL04 & CoNLL04 & NYT & FindVehicle\\
FindVehicle & FindVehicle & FabNER & NYT\\
FabNER & FabNER & FindVehicle & NYT\\
\midrule
\multicolumn{4}{@{}l}{\emph{Llama$\to$Qwen}}\\
CoNLL04 & CoNLL04 & NYT & --\\
FindVehicle & FindVehicle & FabNER & --\\
\midrule
\multicolumn{4}{@{}l}{\emph{Qwen$\to$Mistral}}\\
CoNLL04 & CoNLL04 & NYT & --\\
FindVehicle & FindVehicle & FabNER & --\\
\bottomrule
\end{tabular}
\end{table}

\textbf{Fusion-process parity.} The correct and wrong arms use the same 300-example NYT replay set, three fusion epochs, optimizer, seed, target reader, and loss weights. Across paired logs, mean LM progress values are 0.1722 versus 0.1752 (Qwen$\to$Llama), 0.1771 versus 0.1986 (Llama$\to$Qwen), and 0.1569 versus 0.1578 (Qwen$\to$Mistral). Mean RDM values are 0.1733 versus 0.1601, 0.1587 versus 0.1545, and 0.1814 versus 0.1673, respectively. These values describe training trajectories. The archive exposes no separately named replay-loss series beyond LM and no additional representation-matching series beyond RDM.

\textbf{Historical near/far variant.} In the earlier NYT-only decomposition, FindVehicle is the far control because it changes both task semantics and output format relative to NYT, while Qwen CoNLL04 is the near relation-extraction control. The task-specific matrix generalizes this mapping per target task as listed in Table~\ref{supp:tab:donor-mapping}. For three paired seeds, correct-source F1 is 74.49/74.08/74.08; near-source F1 is 72.63/74.43/74.10; the paired near $\Delta_{\mathrm{source}}$ values are +1.86, $-0.35$, and $-0.02$. The mean is +0.50 F1 with SE 0.69 and 95\% CI [$-2.46$, 3.46], so this near variant does not provide evidence that matched source parameters become a dominant lever. 

\section{Per-Seed and Paired Statistics}
\label{supp:app:paired}

Table~\ref{supp:tab:paired-stats} reports Student-$t$ 95\% confidence intervals over paired seed contrasts. SE is always over paired seeds, not over examples or tasks. The bootstrap intervals use 100,000 paired resamples with a fixed analysis seed.

\begin{table}[t]
\centering\small
\setlength{\tabcolsep}{2pt}
\caption{Paired training-seed statistics for the matched source contrast $\Delta_{\rm src}$ and the constructor-minus-target contrast $C$. Directions use $Q$ for Qwen, $L$ for Llama, and $M$ for Mistral.}
\label{supp:tab:paired-stats}
\begin{tabular}{@{}llrrrrl@{}}
\toprule
Dir. & Contrast & $n$ & Mean & SD & SE & 95\% CI\\
\midrule
$Q{\to}L$ & $\Delta_{\rm src}$ & 5 & 0.52 & 0.36 & 0.16 & [0.07, 0.97]\\
$Q{\to}L$ & $C$ & 3 & 11.33 & 0.36 & 0.21 & [10.45, 12.22]\\
$L{\to}Q$ & $\Delta_{\rm src}$ & 25 & 0.46 & 1.70 & 0.34 & [$-0.25$, 1.16]\\
$L{\to}Q$ & $C$ & 3 & 15.41 & 0.45 & 0.26 & [14.30, 16.53]\\
$Q{\to}M$ & $\Delta_{\rm src}$ & 5 & 0.02 & 0.62 & 0.28 & [$-0.75$, 0.78]\\
$Q{\to}M$ & $C$ & 5 & 14.07 & 3.39 & 1.52 & [9.86, 18.28]\\
\bottomrule
\end{tabular}
\end{table}

The forward construction contrast uses paired per-seed scores for the target constructor and target-only training.

\textbf{Off-target eleven-task $\Delta_{\mathrm{source}}$ distribution.} The NYT-trained Qwen$\to$Llama arms were evaluated off-target on eleven InstructUIE tasks for five paired Correct-task/Task-mismatched source seeds (legacy artifact identifiers \texttt{src}/\texttt{wrongsrc}). These are not eleven independently trained fusion tasks. Figure~\ref{fig:offtarget-attribution} gives the means and intervals. Table~\ref{supp:tab:task-r5} gives additional paired-seed statistics for each task. The cross-task summary uses the eleven task means as its sampling units. Across tasks, the mean is +0.04 F1, the median is +0.08, SD is 1.02, SE is 0.31, and the 95\% CI is [$-0.65$, 0.73]. FindVehicle and mit-movie have point estimates above +1 F1, but their seed-level intervals include zero and remain small relative to the +11.33 Qwen$\to$Llama descriptive recipe gap in Table~\ref{supp:tab:paired-stats}.

\begin{table}[t]
\centering\small
\caption{Additional statistics for the five paired seed differences per task in Figure~\ref{fig:offtarget-attribution}. The median and SE are in F1 points.}
\label{supp:tab:task-r5}
\begin{tabular}{@{}lrrr@{}}
\toprule
Task & Median & SE & Paired $t$-test $p$\\
\midrule
ADE & 0.00 & 0.00 & --\\
CoNLL2003 & $-2.17$ & 2.34 & 0.3426\\
FabNER & 0.31 & 0.69 & 0.6543\\
FindVehicle & 1.62 & 1.27 & 0.4035\\
NYT & 0.47 & 0.16 & 0.0331\\
NYT11 & 0.02 & 0.18 & 0.6731\\
SciERC & 0.14 & 0.14 & 0.8612\\
TweetNER7 & $-0.12$ & 0.74 & 0.3401\\
conll04 & 0.92 & 1.88 & 0.8666\\
mit-movie & 1.41 & 1.74 & 0.5053\\
semval & 0.08 & 0.11 & 0.7265\\
\bottomrule
\end{tabular}
\end{table}

\textbf{Off-target eleven-task recipe-gap distribution.} The paired three-seed Target-constructor and Target-only NYT-trained arms were also evaluated across all eleven tasks. Table~\ref{supp:tab:task-construction} reports the descriptive $C_{\mathrm{task}}=\mathrm{TargetConstructor}_{\mathrm{task}}-\mathrm{TargetOnly}_{\mathrm{task}}$. These off-target evaluations should not be read as new transfer claims or capacity-matched effects. On the target task NYT, the descriptive gap is +11.33 F1 while $\Delta_{\mathrm{source}}$ is +0.52; NYT11 is also large, whereas several unrelated tasks are flat or negative.

\begin{table}[t]
\centering\small
\setlength{\tabcolsep}{2pt}
\caption{Off-target constructor-minus-target F1 for the NYT-trained models over three paired seeds per evaluation task.}
\label{supp:tab:task-construction}
\begin{tabular}{@{}lrrrrr@{}}
\toprule
Task & Mean & Median & SE & 95\% CI & $p$\\
\midrule
ADE & 0.24 & 0.18 & 0.26 & [$-0.89$, 1.37] & 0.4557\\
CoNLL2003 & $-8.22$ & $-7.88$ & 1.37 & [$-14.11$, $-2.32$] & 0.0267\\
FabNER & 1.05 & 1.65 & 0.92 & [$-2.91$, 5.00] & 0.3731\\
FindVehicle & $-13.44$ & $-15.11$ & 1.78 & [$-21.09$, $-5.78$] & 0.0171\\
NYT & 11.33 & 11.29 & 0.21 & [10.45, 12.22] & 0.0003\\
NYT11 & 12.41 & 12.59 & 0.36 & [10.85, 13.96] & 0.0008\\
SciERC & 0.00 & $-0.27$ & 0.35 & [$-1.50$, 1.50] & 1.0000\\
TweetNER7 & $-3.47$ & $-4.02$ & 0.77 & [$-6.79$, $-0.15$] & 0.0460\\
conll04 & 4.81 & 6.90 & 2.21 & [$-4.68$, 14.30] & 0.1610\\
mit-movie & $-1.62$ & 4.61 & 9.79 & [$-43.75$, 40.51] & 0.8840\\
semval & $-1.09$ & $-1.01$ & 0.19 & [$-1.93$, $-0.25$] & 0.0305\\
\bottomrule
\end{tabular}
\end{table}

\section{Same-Task Target-LoRA Equivalence}
\label{supp:app:seed-equivalence}

\begin{table}[t]
\centering\small
\setlength{\tabcolsep}{2pt}
\caption{Agreement between independently trained target LoRAs on the same task. F1 is shown for both seeds. Agreement is the fraction of identical held-out predictions.}
\label{supp:tab:target-seed-equivalence}
\begin{tabular}{@{}lrrrrr@{}}
\toprule
\shortstack{Seed\\pair} & \shortstack{F1 by\\seed} & \shortstack{Exact\\agreement} & \shortstack{Increment\\cosine} & \shortstack{Left\\overlap} & \shortstack{Right\\overlap}\\
\midrule
0--1 & 63.02 / 60.54 & 0.578 & 0.0252 & 0.2302 & 0.0024\\
0--2 & 63.02 / 62.77 & 0.663 & 0.0304 & 0.2365 & 0.0026\\
0--3 & 63.02 / 61.06 & 0.647 & 0.0283 & 0.2303 & 0.0025\\
0--4 & 63.02 / 62.30 & 0.662 & 0.0304 & 0.2344 & 0.0027\\
1--2 & 60.54 / 62.77 & 0.576 & 0.0253 & 0.2287 & 0.0024\\
1--3 & 60.54 / 61.06 & 0.567 & 0.0251 & 0.2309 & 0.0024\\
1--4 & 60.54 / 62.30 & 0.546 & 0.0256 & 0.2233 & 0.0024\\
2--3 & 62.77 / 61.06 & 0.631 & 0.0288 & 0.2315 & 0.0026\\
2--4 & 62.77 / 62.30 & 0.687 & 0.0294 & 0.2305 & 0.0027\\
3--4 & 61.06 / 62.30 & 0.651 & 0.0297 & 0.2332 & 0.0026\\
\bottomrule
\end{tabular}
\end{table}

All five rank-8 LoRAs in Table~\ref{supp:tab:target-seed-equivalence} are independently initialized and trained on the same 300 NYT examples for eight epochs. Checkpoint selection uses the same disjoint development set, and the reported functional comparison uses the same 5,000-example test set. The five test F1 values span only 2.48 points, below the pre-specified 3-F1 comparability threshold fixed before this analysis. Nevertheless, the mean pairwise realized-increment cosine is 0.0278, left-frame overlap is 0.2310, and right-frame overlap is 0.0025. Exact prediction agreement is materially higher at 0.621. This baseline shows that one task can admit multiple low-cosine target updates; cross-family cosine near zero must therefore be interpreted relative to a functional control, not as proof of failed transfer by itself.

\section{Frame/Core Functional Factorial}
\label{supp:app:frame-core-factorial}

\begin{table}[t]
\centering\small
\caption{Balanced frame/core factorial on fixed Llama--NYT target frames. Donor core provenance has negligible task, family, and seed effects, but disrupting the ordered core lowers task performance.}
\label{supp:tab:frame-core-factorial}
\begin{tabular}{lrr}
\toprule
core condition & mean F1 & mean increment cosine\\
\midrule
True & 62.06 & 0.980\\
Shuffled & 53.14 & 0.738\\
Random & 53.45 & 0.757\\
\bottomrule
\end{tabular}
\end{table}

The balanced subset uses three validated Llama--NYT target frames and twelve three-seed donor groups. Donor task, family, and seed-relation coefficients are $-0.022$, $-0.049$, and +0.002 F1, and their core interactions all include zero. Installed left/right target-frame overlap is 1 by construction. The experiment therefore identifies core provenance and ordering conditional on a target frame; it does not project dimension-mismatched Qwen frames into Llama.

\section{Reproduction Offset and Implementation Sanity}
\label{supp:app:offset}

Table~\ref{supp:tab:offset} compares the HeteroFusion Table~1 F1 values with the corresponding six local fused evaluations. NYT differs by +9.40 F1, but the six offsets range from +5.27 to +9.40; we therefore do not describe the shift as constant. The macro-average difference is +7.68.

\begin{table}[t]
\centering\small
\setlength{\tabcolsep}{3.3pt}
\caption{Micro-F1 from HeteroFusion Table~1 and our reproduction on the same six tasks.}
\label{supp:tab:offset}
\begin{tabular}{@{}lrrr@{}}
\toprule
Task & Published & Reproduced & Difference\\
\midrule
mit-movie & 83.29 & 88.56 & +5.27\\
TweetNER7 & 55.04 & 61.30 & +6.26\\
NYT & 62.26 & 71.66 & +9.40\\
conll04 & 63.48 & 72.44 & +8.96\\
FindVehicle & 86.71 & 94.55 & +7.84\\
FabNER & 77.48 & 85.82 & +8.34\\
Avg. & 71.38 & 79.06 & +7.68\\
\bottomrule
\end{tabular}
\end{table}

The task ranking is identical in the paper and local reproduction:
FindVehicle $>$ mit-movie $>$ FabNER $>$ conll04 $>$ NYT $>$ TweetNER7 (Spearman $\rho=1.00$). The local NYT decomposition also preserves Correct-task source $>$ Target constructor $>$ Target-only baseline, although the latter two cells are not in the original table and are therefore an internal, not cross-paper, check.

The recoverable training settings match the paper: rank 8, three source/anchor epochs at learning rate $10^{-4}$, 300 replay examples per involved task, three fusion epochs at $5\times10^{-5}$, $\alpha=0.3$, $\mu_{\mathrm{gate}}=0.10$, $\lambda_{\mathrm{reg}}=0.005$, embedding dimension 1024, eight heads, and 2048 RDM projections. We used greedy generation and the official output formatter for evaluation. The paper PDF and checked-in HeteroFusion archive do not identify the exact preprocessing snapshot, evaluation command, decoding settings, or evaluator revision used for Table~1. Their contribution to the absolute difference is not identified from repository artifacts. The mechanism claims use only reproduction-internal paired deltas, so they do not subtract a paper value from a local value.

\section{Cross-Method Source-Content Audits}
\label{supp:app:functional}

\textbf{LoRASuite.}
The official MiniCPM-S-1B$\rightarrow$MiniCPM-2B route used one gate-passing 1,860-step correct donor, the released CKA mapping, and a fixed 100-example target subset. The contrasts were $F-B=+6.01$ points (95\% paired bootstrap CI [3.77, 8.16]), $P-B=+0.63$ [$-0.21$, 1.46], $S-B=+4.79$ [2.58, 6.96], and $F-S=+1.22$ [$-0.19$, 2.68]. Bootstrap resampling used 10,000 paired test-item draws stratified by task. All arms were nonconstant, parse rates were 99.86--100\%, all 160 LoRA module pairs were live, and $S/F$ each executed exactly 21 optimizer steps. This is a single-seed attribution audit; the intervals do not include training-seed variance. Because LoRASuite uses activation/CKA information, $P$ is classified as P1 rather than pure parameter-only transfer.

\textbf{TransFusion.}
Before scoring, the DTD test removed every byte-level image hash present in train or validation: seven duplicates were removed, leaving 1,873 items and zero exact overlap. Base, correct, and wrong arms shared the target backbone, released re-basin permutations, prompt ensemble, preprocessing, evaluator, and $\alpha=1$. The correct DTD vector gave $C-B=-0.43$ points [$-1.17$, 0.37] and $C-W=-0.05$ [$-0.96$, 0.85] under 10,000 paired bootstrap resamples. Correct and wrong source/transported vectors were nonzero and distinct; both injected target parameter hashes differed from base and from each other. All arms predicted all 47 classes and had 100\% parse rate.

\begin{table}[t]
\centering\small
\setlength{\tabcolsep}{4pt}
\caption{Seed-0 NYT audit of a paper-specification-faithful Trans-LoRA core reimplementation. Teacher diagnostics are computed on the 250 shared filtered inputs.}
\label{supp:tab:translora-audit}
\begin{tabular}{lrr}
\toprule
Arm & NYT F1 & Parse valid (\%)\\
\midrule
Target base ($B$) & 0.36 & --\\
No-adapter Qwen teacher ($N$) & 5.01 & 93.2\\
Wrong CoNLL04 LoRA ($W$) & 6.65 & 97.2\\
Correct NYT LoRA ($C$) & 42.75 & 99.6\\
\bottomrule
\end{tabular}
\end{table}

The primary differences are $C-B=+42.39$, $C-W=+36.10$, $C-N=+37.74$, and $N-B=+4.65$ F1. Candidate generation and discriminator filtering occur once; $N/W/C$ then share the same input IDs and order, target-LoRA initialization seed, 640 optimizer steps, maximum completion length, and fixed final checkpoint. The protocol uses five task demonstrations, but no gold supervision for target-LoRA optimization or checkpoint selection. Teacher completion length differs across arms, so the audit reports actual non-padding target-token exposure rather than claiming token-matched supervision. This single-seed comparison has no training-seed variance estimate. Section~\ref{app:arxiv-routes} reports the follow-up with three student seeds.

\begin{table}[t]
\centering\small
\setlength{\tabcolsep}{4pt}
\caption{Appendix-only floor-level T\&M control on the full 5,000-item NYT test set. It is not used as claim-bearing cross-method evidence.}
\label{supp:tab:tnm-audit}
\begin{tabular}{rrrrrr}
\toprule
Calib. & Base & Correct & Wrong & $C-W$ & $C-B$\\
\midrule
256 & 0.00 & 0.00 & 0.00 & 0.00 & 0.00\\
512 & 0.00 & 0.00 & 0.00 & 0.00 & 0.00\\
\bottomrule
\end{tabular}
\end{table}

Both T\&M settings use the same Llama-3.2-1B recipient, Qwen2.5-7B source base, correct NYT versus wrong CoNLL04 LoRA expert, calibration subset within each row, official evaluator, full 1,792 layer-component fusion pairs, and $\alpha=0.1$ without adaptation. Both correct and wrong fused checkpoints pass full-load validation. Transport RSS is 35.68--35.71 GiB at 256 and 38.73--38.85 GiB at 512, with zero cgroup swap. Because the base has no measurable NYT competence, this result identifies neither useful gain nor transport failure and is excluded from the main cross-method attribution.

\textbf{Excluded archival pilot.}
Earlier drafts used a functional re-growth pilot as behavioral evidence. We remove it from all claim-bearing results because its arms used different checkpoint steps selected with gold NYT development data; the nominal no-source/self arm was actually Llama with an MIT-Movie LoRA; only seed 0 was run; seven probe inputs exactly overlapped the test set; the wrong teacher did not match the relation-extraction output protocol; and the inputs were not generated by the frozen Trans-LoRA audit protocol. These defects are not repaired by source-path verification. The pilot remains only in the internal experiment history and is not used in any table, abstract, conclusion, or quantitative comparison. The matched teacher comparison and its three-seed repeat in Section~\ref{app:arxiv-routes} provide the behavioral positive control.

The original CoNLL04 Dynamic-F run scored 20.22 F1. The five-arm audit reproduced this result with a three-seed mean of 20.24.

\section{Reproduction and Protocol History}
\label{supp:app:reproduction}

The HeteroFusion fusion runs used two RTX 5090 GPUs with 32,607 MiB each. Llama and Qwen Target-only runs used one GPU. Mistral Target-only used two devices with automatic placement. The Mistral-7B-Instruct-v0.3 revision was \texttt{c170c708c41dac92}.

The four-task matrix used a task-independent MIT-Movie recipient anchor within each target family. We excluded an earlier NYT run initialized from an NYT expert that already scored 84.09 F1. For Cross-LoRA, the public artifact does not specify a unique map between the mismatched widths. An earlier T\&M comparison changed the recipient and tokenizer together with the source. The matched pilot in Section~\ref{supp:app:functional} fixes both and compares the donors at 256 and 512 calibration examples.

\section{Null-Correction Disclosure}
\label{supp:app:null-disclosure}

An early evidence ledger conflated the frame principal-cosine scale $\sqrt{r/d}$ with the increment Frobenius-cosine floor. The correct RMS increment-cosine null is $1/\sqrt{d_{\mathrm{out}}d_{\mathrm{in}}}$ and is rank-independent. Direct and base-SVD transport remain at chance under this lower, statistic-matched null; the learned map instead rises above the geometric null but remains functionally weak. We also exclude a previously cited correspondence-rich activation bridge from the correspondence-agnostic class; it uses information outside the declared P0 route.

\section{Recovery and route-specific predictions}
\label{app:arxiv-recovery}

\paragraph{A finite family with computable risks.}
Let the task vary over $h\in\{-1,1\}^d$ and the required behavior
be $(w_1h_1,\ldots,w_dh_d)$. Source and auxiliary observations reveal
the coordinates in sets $I$ and $J$, respectively. Allow the decoder to
return any point in Euclidean space under Euclidean error. Given the
coordinates in $K$, setting each unseen coordinate to zero attains
$R_K^\star=(\sum_{j\notin K}w_j^2)^{1/2}$. Two completions with opposite
signs on the unseen coordinates are $2R_K^\star$ apart, so the triangle
inequality proves optimality. Thus $V^\star_{S\mid Z}=R_J^\star-
R_{I\cup J}^\star$ is exactly computable. Across 5,460 pairs of coordinate
carriers, exhaustive evaluation recovers all five claims in Theorem~1.
Exact joint recovery can require both carriers.

In HeteroFusion, fix the bases, target anchor and training protocol.
Let the task family vary the labeling rule. Two rules can agree on all
300 replay examples yet disagree on an unseen input. The same target
observations then require different behaviors. Within a given task, the
Correct, Near and Far runs replace the donor and refit the
constructor. Their score differences measure this implementation's
dependence on the donor. A lower bound on the ideal value would require
two worlds with the same $(C,Z)$ and behaviors at distance $\Delta$,
together with a joint decoder of error at most $\epsilon$ throughout
the task family. In that case $V^\star_{S\mid Z}\ge
\max(0,\Delta/2-\epsilon)$ by the same triangle inequality.

\paragraph{A prediction for frozen nonlinear features.}
Take fixed sample-centered feature pairs $(x_i,y_i)$ and let
$C_P=\sum_i x_{\pi(i)}y_i^\top/(n-1)$, with $C_I$ denoting the intact
pairing. For $n\ge 2$, choose exactly $m$ fixed indices uniformly, then
draw a uniform single cycle or derangement on the remainder
($n-m\ne1$). Each row retains its partner with probability $m/n$, and
each other row has probability $(n-m)/[n(n-1)]$. Centering gives
$\sum_{i\ne j}x_jy_i^\top=-\sum_i x_iy_i^\top$, hence
\[
  \mathbb E_P[C_P\mid X,Y]=\alpha C_I,\qquad \alpha=(m-1)/(n-1).
\]
This calculation conditions on the actual feature arrays, allowing
nonlinear feature extractors and dependence between rows. If $C_I$ has
rank-$r$ singular gap $g>0$, $\alpha\ne0$, and
$\varepsilon=\|C_P-\alpha C_I\|_{\rm op}<|\alpha|g$, singular-subspace
perturbation bounds the left and right projector errors by
$\min\{1,\sqrt{2}\,\varepsilon/(|\alpha|g-\varepsilon)\}$.

The Dynamic-F performance sweep uses adapter-minus-base activations
and a single cycle on mismatched samples. A separate diagnostic used
absolute last-prompt-token activations from Qwen-NYT layer 24 and
Llama base layer 28, with fixed 64-dimensional PCA projections and a
uniform derangement on the mismatched samples. At $n=300$ each
nonidentity level used 60 distinct permutations of the same cache.
The mean projected attenuation coefficient differed from $\alpha$ by
at most 0.002683. At intact pairing the operator difference to a
separate 300-example reference was 22.58; the reference rank-8 gap
was 1.25. This finite reference does not certify small perturbation.
The downstream F1 curve and the conditional attenuation diagnostic
use different features and runs.

\paragraph{Scope of the lower bound.}
For $d_s,d_t\ge2$, a finite non-Gaussian hard family gives each
sign-vector pair $(x,y)$ probability
$2^{-(d_s+d_t)}[1+\gamma(u^\top x)(v^\top y)]$ for unit $u,v$ and
$0<\gamma\le\min\{1/2,1/\sqrt{d_sd_t}\}$. This restriction guarantees
nonnegative probabilities. Summing out either vector gives uniform
independent signs on the remaining side, and the cross-covariance is
$\gamma uv^\top$. Draw $n$ independent pairs and hide a permutation
of one side, with $m$ fixed indices and a single cycle on the
complement. Averaging the likelihood second moment over hidden cycles
and applying a direction-packing bound gives constant worst-case
error for recovering both directions when, for a universal $c>0$,
\[
 [1+(n-1)\alpha^2]\gamma^2+n\gamma^4\le c(d_s+d_t).
\]
The claim concerns the stated feature observations. Text, teacher
answers, a revealed permutation or access to the models changes the
information available to a learner.

\paragraph{From recovery to task loss.}
Write $h=P_Uh+r$ with $\|P_Uh\|\le B$, $\|r\|\le\rho$, and projector
error $\theta$. A readout with Lipschitz constant $L$ gives output
error at most $e=L(B\theta+\rho+\eta_{\rm map}+\eta_{\rm fit})+
\eta_{\rm head}$, where the last three errors describe the in-subspace
map, training implementation and readout change. This follows by
projecting $P_Uh$ and applying the triangle inequality. If an ideal
transferred predictor reduces baseline risk by $\Delta^\circ$, an
$L_\ell$-Lipschitz loss gives realized improvement at least
$\Delta^\circ-L_\ell\mathbb E[e]$.

For greedy generation, top-two logit margin greater than twice the
logit error in sup norm preserves the reference token. Applying this
test on each reference prefix, with the same tokenizer, EOS and length
cap, controls the first divergence. For document-indexed tuple sets
$P$ and $Q$ from the same parser, let $g>0$ be the number of gold tuples.
Writing micro-F1 as twice the number of true positives divided by
predicted plus gold count gives, on the $[0,1]$ scale,
\[
 |F(P)-F(Q)|\le \min\left\{1,
 \frac{2|P\mathbin{\triangle} Q|}{g+\min(|P|,|Q|)}\right\}.
\]
Good subspace recovery alone leaves the map, ideal advantage and
prediction stability to be established.

\paragraph{Applicability across routes.}
Dynamic-F provides the paired-feature setting above. For LoRASuite,
the common-token map uses uncentered OLS. For fixed design matrix
$X$, a target perturbation $E$ changes the minimum-norm solution by
$X^\dagger E$. The layer selection uses minibatch HSIC-based CKA and
the head selection uses matching scores. An optimum is preserved
when its lead over every alternative exceeds twice a uniform error
bound on the candidate scores. For the static learned map, expert
pairs are sampled without replacement, and columns from one task
share a donor. At fixed design and ridge penalty $\lambda>0$, changing
the response by $E$ changes the ridge coefficient by at most
$\|E\|_{\rm F}/(2\sqrt\lambda)$ in Frobenius norm, by the singular
values of the ridge operator. HeteroFusion learns from parameters and
replay, Trans-LoRA learns from teacher tokens, and TransFusion uses a
known parameter-coordinate rebasing. Their matched controls probe
those respective channels.

\section{Paired HeteroFusion controls}
\label{app:arxiv-hf}

The additional cohort used a fixed out-of-task MIT-Movie target
anchor, fixed source donors, and 300 target examples. The new anchor,
upstream checkpoints and input handling distinguish it from the
original three-seed matrix. Correct and Near share the target data,
optimizer, constructor initialization and evaluator within each
pair. Table~\ref{tab:seed-differences} reports full-test differences.
Task scores are micro-F1 on the 0--100 scale under the project parser.

\begin{table}[t]
\centering\small
\begin{tabular}{@{}lrrrrr@{}}
\toprule
Task & Seed 0 & Seed 1 & Seed 2 & Seed 3 & Seed 4\\
\midrule
NYT         & $-2.67$ & $-1.07$ & $-1.25$ & $-0.54$ & $-0.08$\\
CoNLL04     & 0.04 & 1.10 & 0.25 & 3.33 & $-3.52$\\
FindVehicle & $-2.36$ & $-1.34$ & 9.19 & $-4.01$ & 0.69\\
FabNER      & $-0.03$ & 0.28 & $-0.47$ & $-0.02$ & 0.17\\
\bottomrule
\end{tabular}
\caption{Correct minus Near in the five-seed cohort. Means and
intervals use the unrounded paired differences.}
\label{tab:seed-differences}
\end{table}

The respective task means and paired training-seed 95\% intervals are
$-1.12$ [$-2.34$, 0.09], $+0.24$ [$-2.83$, 3.31], $+0.43$
[$-6.00$, 6.87], and $-0.02$ [$-0.37$, 0.34]. For the fixed four-task
average, we first averaged signed differences within each shared
seed, then formed a $t$ interval across five seed averages. The mean
is $-0.1154$, SE 0.5414, and 95\% CI [$-1.619$, 1.388] with four
degrees of freedom. For the $\pm2$ F1 margin specified before
collecting these results, the two one-sided tests give $p=0.0127$
and $p=0.0087$, hence TOST $p=0.0127$ (90\% CI [$-1.27$, 1.04]).
Positive and negative effects
may offset across tasks. Resampling the same test-input clusters
across arms 10,000 times, with models fixed, gives [$-0.49$, 0.26].
The original three-seed design had estimated minimum detectable
differences of 3.89, 1.66, 30.15 and 1.35 F1, in the same task
order, using historical paired standard deviations, a two-sided
5\% test and 80\% power.

\paragraph{Wrong donors and training resources.}
On CoNLL04, three independently trained wrong-source NYT adapters
gave mean Correct$-$Wrong differences of $+0.46$, $+0.46$, and
$-0.52$ F1 over the same three downstream seeds. The SD across these
three donor means was 0.57 F1. Each donor's training-seed interval
lay inside $\pm2$ F1. This comparison covers three instances of
one wrong task.

The target-side reader comes from the target-family MIT-Movie anchor.
None removes donor content while retaining the anchor writer start and
RDM regularizer. Ctor also removes donor content, uses a zero writer
start and disables RDM. Both retain target-side
anchor information. A resource comparison on CoNLL04 used 300 target
examples, 111 updates and equal initial logits. The small constructor
and direct writer trained 10,873,747 and 11,010,048 parameters,
respectively. Their three-seed difference on the cleaned test set
was $+2.16$ F1 [$-1.66$, 5.97], or $+2.20$ on the full set. The
constructor shares its $B$ parameterization across layers. The
original recipe difference of $+10.94$ therefore cannot be assigned
to parameter count alone.

\newpage
\section{Additional route diagnostics}
\label{app:arxiv-routes}

\paragraph{Teacher behavior.}
For Trans-LoRA we regenerated responses for the original 250 input
IDs and held each teacher's data fixed over three student seeds,
matching the two arms' initialization, order and 640 updates. Both
teachers share the vocabulary and output specification, and 99.6\%
of outputs from each yield nonempty parses. Token entropy recomputed
under teacher forcing on saved completions, excluding special tokens,
was 0.099 and 0.134 nats, respectively. These quantities measure
output properties. The upstream budgets differed (30,000 NYT versus
about 5,000 CoNLL04 examples). Correct$-$Wrong was $+36.96$,
$+36.95$, and $+37.29$ F1 across student seeds, with mean $+37.07$
[36.58, 37.55]. The interval conditions on these particular inputs
and teachers.

\paragraph{FabNER generation failure.}
In the original Qwen-to-Llama Dynamic-F setting, correct activations
scored 21.15 F1 below the no-source arm and 19.02 below the wrong
source. We rebuilt the alignment after the original cache could not
be recovered. In the rebuilt affine pipeline, Correct$-$Wrong was
$-1.40$ [$-3.99$, 1.19]. At seed 0, among sequences that reached 256
tokens without EOS, 1,754 of 1,866 correct-source and 1,114 of 1,168
wrong-source sequences ended in a repetitive loop. Removing the map
intercept changed Correct by $-0.68$ [$-2.74$, 1.39] and Wrong by
$+11.00$ [9.96, 12.04]. Loops occur in both arms, and the gain from
removing the intercept was confined to Wrong in the rebuilt setting.
The cause of the much larger historical deficit remains open.

\paragraph{Published operating points.}
On SVAMP, one LoRASuite run scored 38.0\% against a published
36.5\%, while the matched default initialization scored 40.2\%.
The effect of transformed initialization under the released parser
was $-2.2$ percentage points [$-4.4$, $-0.1$]. A continuation-only
parser applied to the same generations gave $-1.7$ [$-4.1$, 0.7].
For TransFusion, using the released numerical scoring order on all
1,880 DTD images gave 47.02\% for the correct vector against a
published 47.71\%, and 47.07\% for the wrong vector. Their difference
was $-0.05$ points [$-0.96$, 0.85] by paired image-cluster bootstrap.
These test intervals hold model weights fixed. Table~\ref{tab:frozen-endpoints} in the main text reports a two-task LoRASuite aggregate and the leakage-cleaned
1,873-image TransFusion evaluation.

\end{document}